\documentclass[10pt]{article}
\usepackage[accepted]{tmlr}
\usepackage{amsmath}
\usepackage{graphicx}
\usepackage{booktabs}
\usepackage{xcolor}
\usepackage{tcolorbox}
\tcbuselibrary{skins,breakable}
\usepackage{etoolbox}
\usepackage[hidelinks]{hyperref}
\hypersetup{
  pdftitle={When Vision Needs a Second Look: Tool-Augmented Iterative Perception for Earth Observation},
  pdfauthor={Atul Dev, Shivank Garg, Gaurav Kumar Nayak}
}

\newtcolorbox{promptbox}[1][]{
  enhanced, breakable, colback=gray!10, colframe=black,
  colbacktitle=black, coltitle=white, title={#1}, fonttitle=\bfseries,
  boxrule=0pt, top=0pt, bottom=0pt, left=0pt, right=0pt, sharp corners
}

\newcommand{\projectpage}{%
  \textnormal{\textbf{Project Page:} {\url{https://atulgithub2.github.io/GeoScoutAgent/}}}%
}

\makeatletter
\patchcmd{\@maketitle}
  {\vskip \aftertitskip}
  {\vskip 0.18in
   \projectpage
   \vskip 0.18in}
  {}{\PackageWarning{tmlr}{Could not patch @maketitle}}
\makeatother

\title{When Vision Needs a Second Look: Tool-Augmented \\Iterative Perception for Earth Observation}

\author{
\name Atul Dev\thanks{Equal contribution} \email atul\_d@ma.iitr.ac.in \\
\addr Indian Institute of Technology (IIT) Roorkee
\AND
\name Shivank Garg\footnotemark[1] \email shivank\_g@mfs.iitr.ac.in \\
\addr Indian Institute of Technology (IIT) Roorkee
\AND
\name Gaurav Kumar Nayak\thanks{Corresponding author} \email gauravkumar.nayak@mfs.iitr.ac.in \\
\addr Indian Institute of Technology (IIT) Roorkee
}

\def\month{08}
\def\year{2026}
\def\openreview{\url{https://openreview.net/forum?id=7yUrnyFgEq}}

\begin{document}

\maketitle

\begin{abstract}
Earth Observation (EO) uses satellite and aerial imagery to monitor the Earth's surface, supporting critical applications in infrastructure, agriculture, and climate change. As governments and industry scale EO pipelines, reliable automation has become essential. Yet, current Vision-Language Models are limited to coarse-grained perception, struggling to execute the precise, multi-step reasoning required for real-world Earth observation tasks. Recent evaluations on benchmarks like GeoBench-VLM highlight this shortcoming: even state-of-the-art models show low accuracy and frequently struggle with tasks requiring precise numerical reasoning and domain-specific knowledge, such as object counting, crop-type classification, and assessing vegetation health. These limitations stem from their static, monolithic inference pipeline, which prevents adaptive analysis and error correction.
To address these limitations, we introduce \textit{GeoScout-Agent}, an autonomous agentic framework designed to overcome these constraints by coupling GPT-5-mini's tool capabilities. The system, built upon LangChain, dynamically invokes code execution, progressive zooming, sharpening, and external context verification, while DINOv3 and SAM3 provide zero-shot segmentation and high-quality feature extraction for richer LLM context. This coordinated framework enables the model to iteratively decompose, validate, and refine its predictions rather than relying on a single forward pass.
Evaluated on GeoBench-VLM, GeoScout-Agent consistently improves over its corresponding tool-free baseline. \textit{GeoScout-GPT5mini Agent} iteratively refines intermediate predictions, improves geospatial understanding, and achieves a relative $17.3\%$ improvement across the evaluated tasks over the baseline approach.
\end{abstract}

\section{Introduction}
\label{sec:intro}
Geospatial reasoning is inherently an active and iterative process. Human analysts do not interpret satellite imagery through a single static view; instead, they dynamically zoom into regions of interest, enhance visual contrast, isolate object clusters, and cross-check local evidence before arriving at a decision. In contrast, most contemporary vision-language models (VLMs) operate in a passive, single-pass manner. They consume a fixed-resolution image and produce an answer without the ability to manipulate visual input or verify intermediate hypotheses. This limitation becomes particularly severe in Earth observation, where small objects such as vehicles and rooftops, environmental artifacts including haze and shadows, and subtle spatial cues frequently determine the correct interpretation.

Recent benchmarks such as GeoBench-VLM~\citet{danish2025geobench} make this limitation of single-pass VLM inference in geospatial reasoning explicit. Even state-of-the-art systems, including LLaVA-OneVision~\citep{li2024llava}, plateau at roughly $41\%$ accuracy and exhibit systematic failures in tasks that require numerical precision, multiscale inspection, or spatial localization such as Building Counting, Vehicle Counting, Crop Classification, and Tree Health Assessment. These errors are not merely a consequence of model capacity, but stem from the rigidity of monolithic inference pipelines that prevent adaptive analysis and error correction.

At the same time, the computer vision community has produced powerful perception models, including foundation encoders and segmentation systems that can be applied to remote sensing imagery. Models such as DINOv3~\citep{simeoni2025dinov3} and SAM3~\citep{carion2025sam} offer strong zero-shot detection and instance-level reasoning capabilities, yet they are typically deployed as standalone predictors or offline preprocessing steps. While similar agentic integrations have been explored in other domains, their use as controllable perception modules within Earth observation reasoning systems remains comparatively underexplored. Bridging this gap requires rethinking geospatial reasoning as an iterative reasoning process in which perception modules act as controllable subroutines rather than static feature extractors.

Rather than introducing a new vision backbone, this work studies Earth observation reasoning as an iterative perception, verification, and reasoning process over raw imagery. Within this setting, the model can iteratively inspect image regions, invoke specialized tools, and refine its prediction based on intermediate evidence. This formulation is particularly relevant for EO tasks involving small objects, dense scenes, and subtle spatial cues that are often challenging for single-pass inference.

We instantiate this idea in \textit{GeoScout-Agent}, an agentic Earth Observation framework that implements tool-augmented perception for geospatial reasoning. Our system integrates a base vision-language model, GPT-5-mini~\citep{openai2025gpt5mini}, with a graph-based agent controller built on LangChain~\citep{topsakal2023creating}, enabling the model to iteratively inspect imagery, invoke specialized tools, and refine its predictions based on intermediate visual evidence. The agent is equipped with a suite of EO-relevant tools, including multiscale zoom for adaptive resolution control, image sharpening for degraded satellite data, DINOv3-based unsupervised visual discovery, SAM3-based zero-shot segmentation for region-level reasoning, and Python code execution for deterministic image analysis. By embedding these tools within a unified perception-reasoning loop, the agent supports iterative refinement of geospatial predictions using intermediate visual evidence.
Our main contributions are as follows:
\begin{itemize}
    \item We propose \textit{GeoScout-Agent}, an agentic framework for Earth observation that transforms geospatial reasoning from single-pass VLM inference into an iterative tool-augmented reasoning framework.
    \item We integrate multiple specialized vision and analysis tools as controllable subroutines within a language-driven agent, enabling multiscale inspection, segmentation-assisted counting, and iterative refinement.
    \item We demonstrate consistent improvements over the corresponding tool-free baseline, particularly for dense object counting and spatial reasoning tasks, highlighting the limitations of passive VLMs and the benefits of iterative perception.
\end{itemize}

\begin{figure*}[t]
    \centering
    \includegraphics[width=\textwidth,
        alt={A satellite image and question pass to GPT-5-mini. A parser routes requests to five tools and returns their observations to the model until it gives a final answer.}]{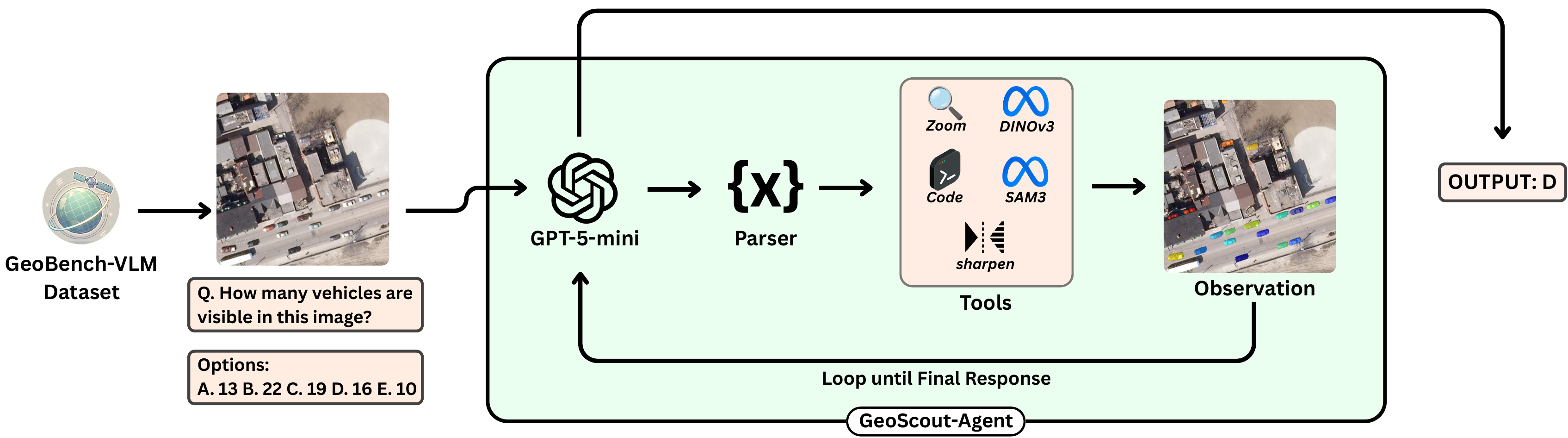}
   \caption{Framework overview of GeoScout-Agent, a tool-augmented Earth Observation (EO) agent. Given a question and a satellite image, GeoScout-Agent iteratively reasons over visual evidence and invokes specialized tools including multiscale zoom, image sharpening, DINOv3-based unsupervised object discovery, SAM3 zero-shot segmentation and code execution. Tool outputs are fed back into the reasoning loop, enabling progressive hypothesis refinement and error correction until a final, validated prediction is produced.}
    \label{fig:overviewflow}
\end{figure*}

\section{Related Work}

\subsection{Vision-Language Models for Earth Observation}
\label{sec:related_passive}

Recent work has adapted general-purpose vision-language models to Earth observation through fine-tuning, dataset curation, or multi-sensor alignment. Systems such as GeoChat~\citep{kuckreja2024geochat}, LHRS-Bot~\citep{muhtar2024lhrsbotempoweringremotesensing}, EarthDial~\citep{soni2025earthdial}, and SkySense~\citep{luo2024skysensegptfinegrainedinstructiontuning} enable natural language interaction with satellite imagery and improve accessibility for downstream users. More recently, RSCoVLM \citep{li2026cotrainingvisionlanguagemodels} and GeoLLaVA-8K \citep{wang2025geollava8kscalingremotesensingmultimodal} further extend VLM coverage to remote sensing by incorporating contrastive objectives and high-resolution training data, respectively. While effective for coarse scene understanding and captioning, these approaches largely operate under a single forward-pass inference paradigm. As a result, they struggle with tasks that require numerical precision, dense object counting, or spatial verification, limitations that are systematically exposed by GeoBench-VLM evaluations.

Parallel to VLM development, the computer vision community has produced strong foundation models for remote sensing perception. SkyMoE \citep{liu2025skymoevisionlanguagefoundationmodel} proposes a mixture-of-experts architecture to specialize distinct model components across EO task types. GeoVis \citep{zhang2025geovisgeospatiallyrewardedvisual} focuses on visual grounding in aerial imagery, while REST \citep{11163637} advances semantic segmentation of remote sensing scenes. Models such as DINOv3~\citep{simeoni2025dinov3} provide robust unsupervised visual representations, while segmentation frameworks like SAM3~\citep{carion2025sam} enable high-quality zero-shot instance masks across domains. While these specific models are recent, prior EO pipelines have employed similar representation learning and segmentation models primarily as static preprocessing components or independent predictors~\citep{xiao2025foundationmodelsremotesensing}. Their outputs are consumed once, without allowing a language model to adaptively invoke, refine, or cross-check visual evidence. In contrast, our work integrates these perception models as callable tools within an agentic loop, allowing the language model to selectively apply segmentation, discovery, and analysis in response to intermediate failures.

\begin{figure*}[t]
    \centering
    \includegraphics[width=\textwidth,
        alt={The baseline selects C for a vehicle count in an aerial image. The reference answer is D.}]{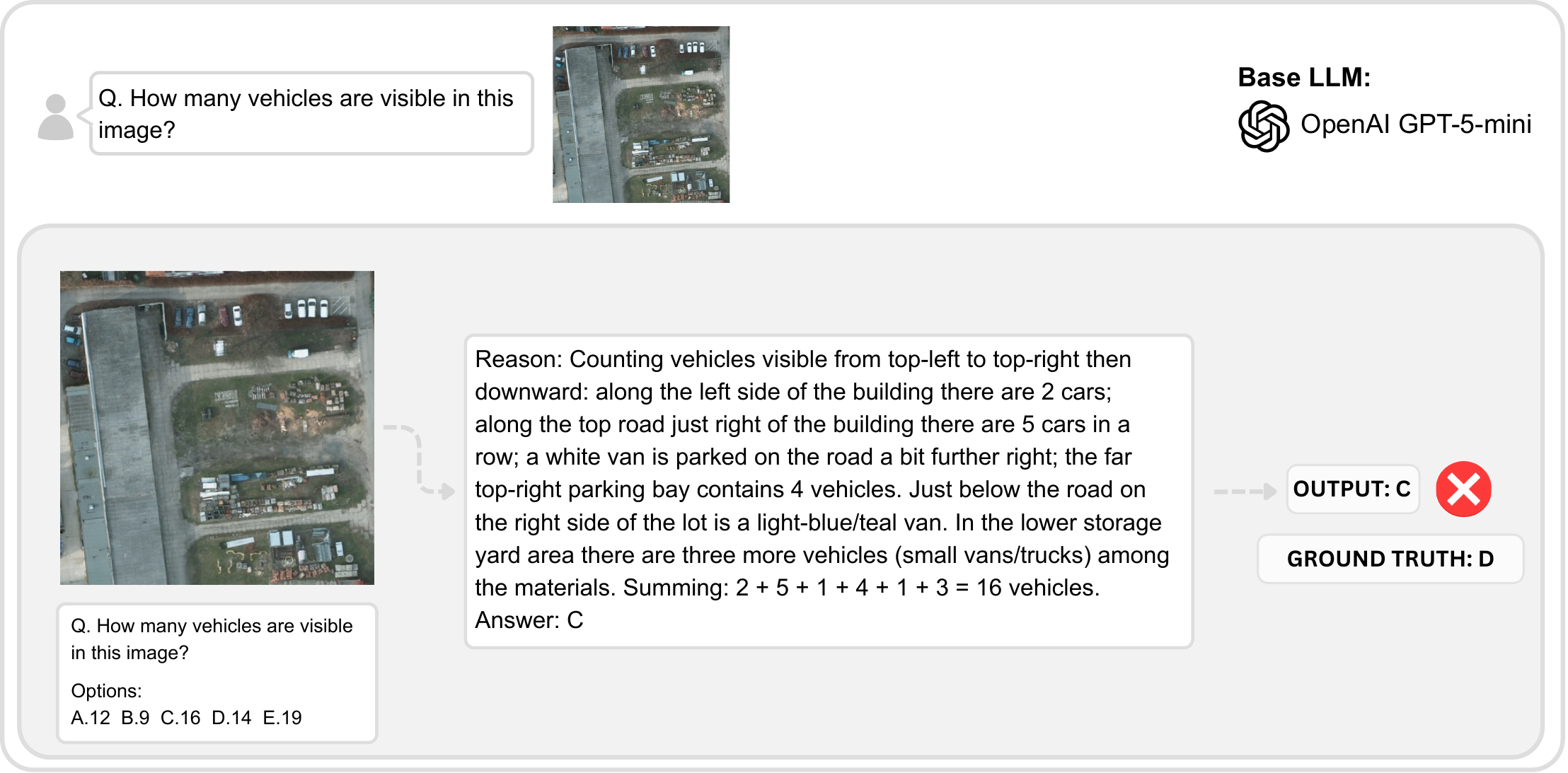}
    \caption{Failure case of the base GPT-5-mini model on a dense vehicle counting task. Despite generating a plausible and internally consistent reasoning trace, the model produces an incorrect count due to occlusion, object adjacency, and limited visual resolution, highlighting the brittleness of single-pass inference without explicit visual verification.}
    \label{fig:gpt5miniwithouttool}
\end{figure*}

\subsection{Agentic Vision-Language Approaches for Earth Observation}
\label{sec:related_agents}

Recent efforts explore agent-based formulations for EO reasoning, aiming to decompose complex geospatial tasks into sequences of tool calls. GeoFlow~\citep{bhattaram2025geoflowagenticworkflowautomation} proposes workflow automation through predefined execution graphs optimized for efficiency, but lacks adaptive visual feedback during inference. Remote Sensing ChatGPT~\citep{guo2024remotesensingchatgptsolving} and related systems employ LLM-driven planners to orchestrate external remote sensing models, with visual information primarily injected via captions and tool outputs rather than end-to-end image-driven reasoning.

Several domain-specific agents target narrowly scoped EO tasks. TreeGPT~\citep{du2023treegptmodularlargelanguage} focuses on forestry applications such as tree segmentation and ecological parameter estimation, while Change-Agent~\citep{liu2024changeagentinteractivecomprehensiveremote} addresses bi-temporal change detection through instruction-following workflows. GeoMap-Agent~\citep{huang2025peaceempoweringgeologicmap} targets geological mapping with structured visual inputs. Although effective within their respective domains, these systems rely on task-specific templates or qualitative reasoning and do not support general-purpose, iterative visual verification across heterogeneous EO tasks.

More recent efforts closer to our setting include ZoomEarth \citep{liu2025zoomearthactiveperceptionultrahighresolution}, which introduces a two-stage crop-and-zoom mechanism to adaptively inspect image regions at finer resolution, and ZoomSearch \citep{zhou2025lookmatterstrainingfreeultrahr}, which combines zooming with retrieval-augmented reasoning to support geospatial question answering. Our agentic workflow follows the reasoning-and-acting paradigm introduced by ReAct \citep{yao2023reactsynergizingreasoningacting}, extending it with Earth observation-specific perception tools. Earth-Agent \citep{feng2026earthagentunlockinglandscapeearth} proposes an LLM-centered orchestrator with modular tool routing for general EO pipelines. HTAM \citep{li2025designingdomainspecificagentshierarchical} introduces a hierarchical task abstraction mechanism for structured agent design in remote sensing. These systems represent important steps toward adaptive EO reasoning; however, they differ from our approach in key respects. ZoomEarth's adaptive zoom is triggered only when a low-confidence criterion is met and does not support multi-tool iteration or segmentation-assisted verification. ZoomSearch relies primarily on retrieval rather than direct visual manipulation. Earth-Agent's publicly released implementation is primarily designed for its target benchmark, with its workflow tailored to that setting.

RS-Agent~\citep{xu2024rs} represents the closest conceptual precursor to our work. It introduces an LLM-centered controller that routes queries to external tools and retrieval systems. However, its primary emphasis lies in knowledge retrieval and decision routing, rather than visual grounding. While RS-Agent possesses image processing tools, visual inputs are not dynamically manipulated for iterative verification, and intermediate perception errors cannot be corrected once a tool call is made. In contrast, \textit{GeoScout-Agent} treats vision as an explicit component within an iterative reasoning loop, allowing multiscale zooming, sharpening, segmentation, and code-based analysis to be invoked as needed during inference. Building on prior agentic vision-language work, we present a fully instantiated EO system that performs closed-loop perception, verification, and reasoning directly over raw satellite imagery.

\section{Methodology}

\subsection{Framework Architecture}
We formalize the geospatial reasoning process as a graph-based agent framework within the LangChain ecosystem~\citep{langchain}. The architecture consists of a directed graph containing two primary nodes:

\textbf{Reasoning Node (Agent):} A GPT-5-mini instance that analyzes the current AgentState, reasoning over the conversation history and visual evidence to generate tool calls or a final response.

\textbf{Execution Node (Tools):} A runtime environment that parses tool calls, executes the corresponding Python routines or model inference (e.g., SAM3, DINOv3), and appends the outputs to the state.

The AgentState is implemented as an ordered message list that persistently accumulates all user inputs, agent actions, and tool outputs. This additive state representation preserves the full interaction trace across iterations, enabling \textit{GeoScout-Agent} to reason over prior visual evidence and intermediate computations rather than relying only on the most recent observation.

\begin{figure*}[ht]
    \centering
    \includegraphics[width=\textwidth,
        alt={A sequence of DINOv3, SAM3 and zoom outputs shows the agent checking the vehicle count and selecting D.}]{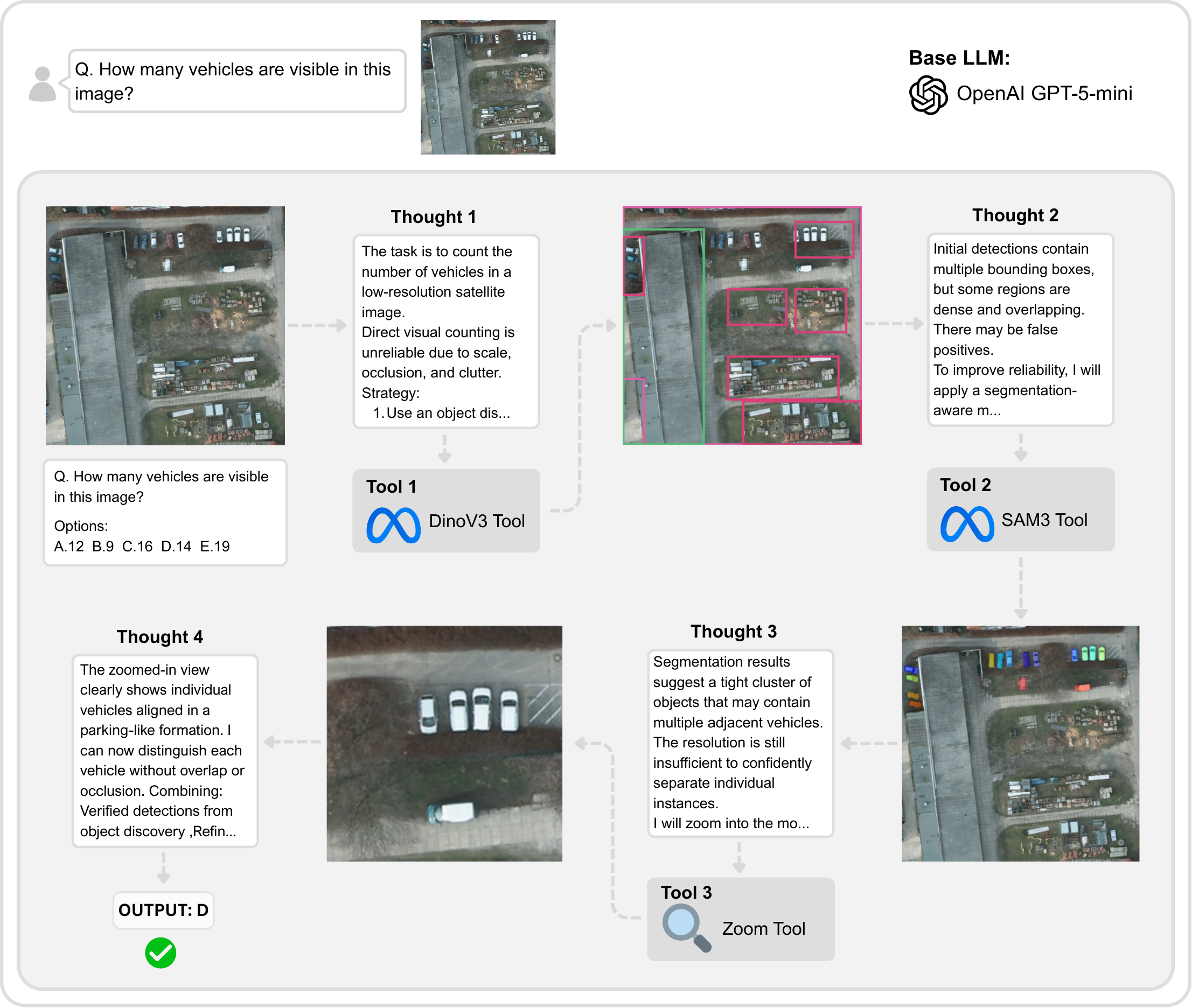}
    \caption{Successful vehicle counting with GeoScout-Agent. The agent incrementally refines its hypothesis through object discovery, segmentation, and targeted zooming, enabling reliable instance separation in a cluttered scene and yielding the correct final prediction via iterative visual verification.}
    \label{fig:gpt5miniwithtool}
\end{figure*}

\subsection{Vision Language Controller}
The central decision engine of the system is a GPT-5-mini model configured as the orchestrator (Fig~\ref{fig:overviewflow}). At each iteration, \textit{GeoScout-Agent} receives the full AgentState and decides whether additional evidence is required. It then either invokes one or more tools or produces a final answer. Tool outputs are appended to the state, allowing subsequent reasoning steps to condition explicitly on intermediate perceptual and computational results.

\subsection{Visual Perception and Dynamic Analysis Tools}
To support fine-grained geospatial reasoning, \textit{GeoScout-Agent} is equipped with a modular set of vision tools that combine high-capacity neural models with lightweight image manipulation and numerical analysis utilities. These tools operate independently of the VLM and can be invoked at any time. Crucially, visual artifacts produced by any tool (e.g., masks, crops, enhanced views) are recursively appended to the multimodal context, enabling direct reasoning over the transformed state.

\textbf{Specialized Vision Modules}
We integrate two vision foundation models as specialized perceptual components.

\textbf{SAM3 Instance Segmentation.} Given an image and a textual query, SAM3 produces zero-shot instance masks with associated confidence scores, enabling object counting, region isolation, and pixel-level analysis.

\textbf{DINOv3 Unsupervised Detection.} DINOv3 performs class-agnostic object discovery by clustering dense visual features and extracting bounding boxes for salient regions, supporting exploratory analysis when object categories are unknown.

\textbf{Image Manipulation and Analysis Tools}
\textit{GeoScout-Agent} can also invoke procedural tools for targeted visual refinement:

\textbf{Python Code Execution.} A flexible execution interface that allows deterministic image analysis and transformation, including pixel statistics, geometric operations, and custom filters using OpenCV-based Python code execution.

\textbf{Zoom and Sharpen.} The zoom tool performs adaptive field-of-view control by cropping image regions around agent-selected normalized coordinates and resizing them to a fixed resolution, enabling focused inspection of small or dense structures. The sharpen tool applies an unsharp mask to enhance edges and contrast in degraded or hazy imagery.

\textbf{Web Search.} \textit{GeoScout-Agent} can invoke web retrieval when visual evidence alone is insufficient and the task requires external factual knowledge. This capability is intended for settings where identification may depend partly on world knowledge, such as distinguishing visually similar fine-grained categories. However, web search was not invoked on any GeoBench-VLM evaluation sample; therefore, all reported benchmark results are obtained without external retrieval. Web search is thus an optional auxiliary capability of the general framework rather than a component used in the reported evaluation.

\subsection{Inference Workflow}
Inference proceeds through an iterative perception-reasoning loop defined by the LangGraph cycle. At each iteration, \textit{GeoScout-Agent} evaluates the current state, determines whether additional evidence is required, and either invokes tools or generates a final response. Tool outputs are appended to the state and incorporated into subsequent reasoning steps.

Termination is governed by explicit control policies. The loop terminates if any of the following conditions is satisfied: (1) The agent produces a final answer without requesting further tools, (2) A predefined maximum number of tool calls is reached (fixed to $3$ across all experiments), or (3) An empty response is detected.

In cases (2) and (3), forced synthesis is triggered, wherein the LLM is invoked without tool bindings to generate a final textual answer. The graph is additionally compiled with a recursion limit of $20$ to prevent unbounded execution.
These safeguards ensure bounded computation, prevent infinite loops, and guarantee that inference always yields a textual prediction.

\begin{figure*}[t]
    \centering
    \includegraphics[width=\textwidth,
        alt={A heatmap compares 15 models across 17 tasks. GeoScout-GPT5mini averages 0.610 and GPT-5-mini averages 0.520.}]{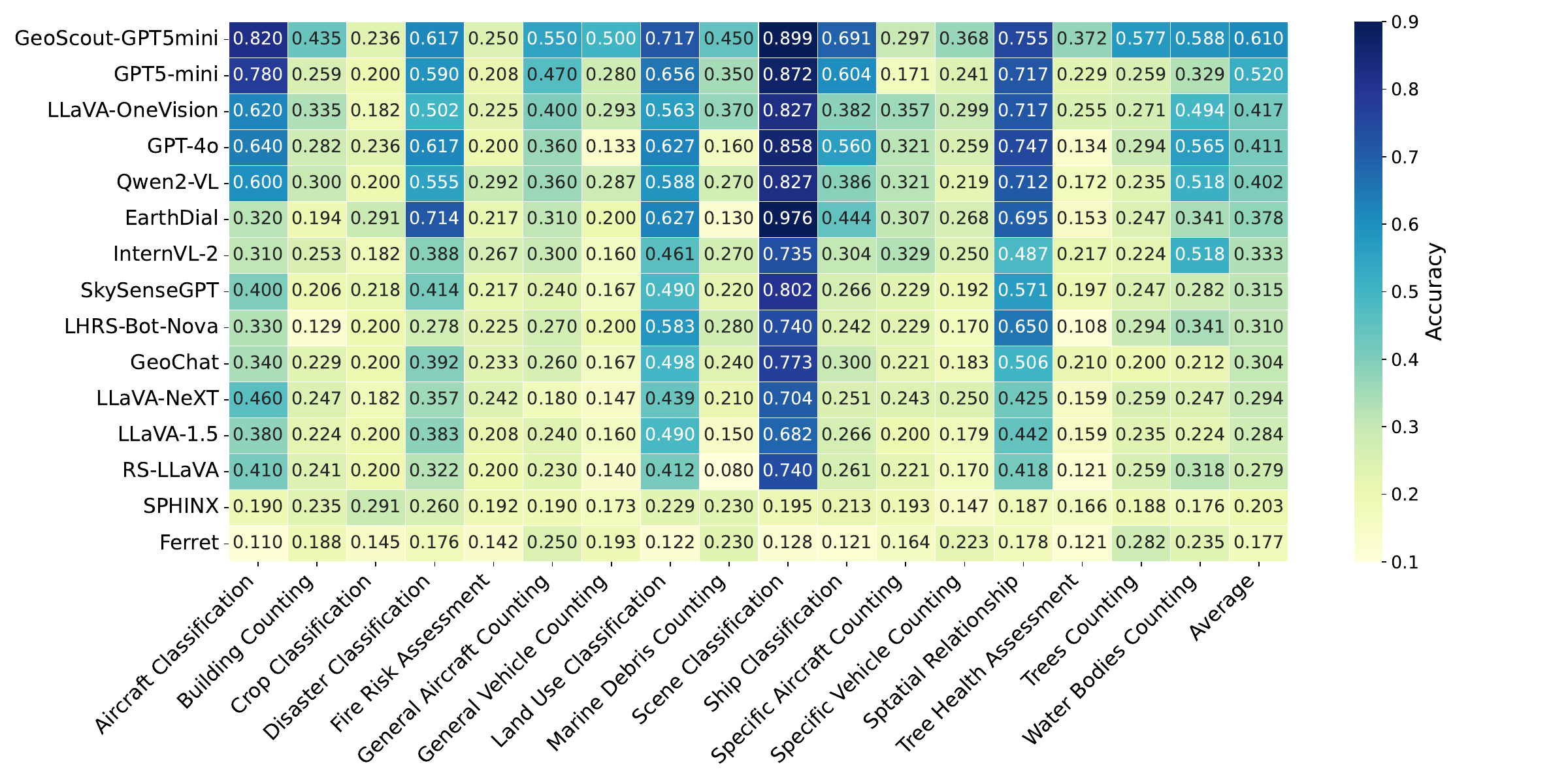}
   \caption{Task-level accuracy heatmap of vision-language models on GeoBench-VLM. Tool-augmented inference consistently improves performance over single-pass baselines, particularly for object counting, scene understanding, and spatial reasoning, illustrating the impact of iterative visual reasoning.}
    \label{fig:heatmap}
\end{figure*}

\section{Experiments and Results}
\label{sec:results}

\subsection{Experiments Across Task Categories}
\label{sec:task_categories}
Beyond the standard GeoBench-VLM suite \citep{danish2025geobench}, we evaluate four additional models to isolate the impact of our agentic framework.
GeoScout-Agent is evaluated on four of the five GeoBench-VLM task categories: \textit{single-image VQA}, \textit{temporal reasoning}, \textit{referring expression detection}, and \textit{image captioning}. The reference segmentation task is excluded because it requires pixel-level mask generation, which is not supported by text-only generation interface. Consequently, all reported results and baseline comparisons are restricted to this common four-task evaluation subset.

We employ GPT-5-mini and Qwen3-VL-30B-A3B-Instruct \citep{bai2025qwen3vltechnicalreport} as our primary tool-free baselines. We then compare these against their respective agentic counterparts, GeoScout-GPT5mini and GeoScout-Qwen3. For both GeoScout variants, the base models are augmented with our agentic framework, providing access to a suite of tools to facilitate iterative visual inspection and verification. Example tasks from all categories are shown in Appendix~\ref{geobenchexamplesappendix}.

All experiments were conducted on two NVIDIA A6000 GPUs using a temperature setting of 0.3 throughout. For segmentation, SAM3 was configured with a threshold of 0.5. Object detection was handled by DINOv3 with the input image resized to a shorter side of 518 pixels, patch size of 14, and 4 clusters, using a box threshold of 0.02 and a fixed random seed of 42 for reproducibility. Image processing tools were set with a sharpening intensity of 2.0, radius of 2, and threshold of 3, along with a zoom factor of 2.0 and an output size of 448. A complete summary of all hyperparameters is provided in Table~\ref{tab:hyperparameters_table} in Appendix~\ref{hyparameter}.

\textbf{Scene Understanding:}
Scene understanding tasks span agriculture, urban planning, and environmental monitoring. These tasks are challenging due to subtle inter-class differences and limited spatial resolution. Compared to the tool-free baseline, \textit{GeoScout-GPT5mini} consistently improves performance, outperforming all single-pass VLMs on this category (Table~\ref{tab:fitted_single}). This gain is primarily attributable to the agent's iterative refinement process. As shown by the component ablation (Appendix~\ref{app:component_analysis}), individual perception tools exhibit heterogeneous effects across classification tasks, while iterative refinement provides the dominant contribution to overall classification performance.

\textbf{Object Classification:}
Object classification tasks, such as identifying ships and aircraft, are central to maritime surveillance and airspace monitoring. \textit{GeoScout-GPT5mini} achieves a +$7.17$ pp ($10.84\%$ relative) improvement over the baseline, indicating that iterative inspection contributes in visually similar categories, where single-pass inference often fails. Consistent with the above analysis, these gains arise primarily from iterative refinement, while individual perception tools exhibit task-dependent effects rather than consistent improvements across classification tasks.

\begin{table*}[ht]
\caption{VLMs accuracies across geospatial tasks. Evaluation
includes event detection, object classification, counting, scene understanding, and image captioning.}
\label{tab:fitted_single}
    \begin{center}
    \setlength{\tabcolsep}{4.5pt}
    \begin{tabular}{lccccc}

        \toprule
        \textbf{Model} & \textbf{Event Det} & \textbf{Object Cls} & \textbf{Counting} & \textbf{Scene Und} & \textbf{Image Cap} \\
        \midrule

GPT-4o \citep{hurst2024gpt}         & 0.4726          & 0.5863 & 0.3965          & 0.7114          & 0.6418          \\
EarthDial \citep{soni2025earthdial}       & \textbf{0.5418} & 0.4039          & 0.3626          & \underline{0.7705} & 0.5378          \\
Qwen2-VL \citep{wang2024qwen2vlenhancingvisionlanguagemodels}        & 0.4640          & 0.4560          & 0.4019          & 0.6761          & 0.5895          \\
LLaVA-OneVision \citep{li2024llava} & 0.4063          & 0.4593          & \underline{0.4377} & 0.6636          & 0.6317          \\
SkySenseGPT \citep{luo2024skysensegptfinegrainedinstructiontuning}     & 0.3458          & 0.3094          & 0.3119          & 0.6205          & 0.6416          \\
InternVL-2 \citep{chen2024internvl}       & 0.3458          & 0.3062          & 0.3280          & 0.5727          & 0.5968          \\
GeoChat \citep{kuckreja2024geochat}         & 0.3372          & 0.3127          & 0.2922          & 0.6091          & 0.4395          \\
LHRS-Bot-Nova \citep{li2025lhrs}   & 0.2594          & 0.2704          & 0.3286          & 0.6330          & 0.6275          \\
LLaVA-NeXT \citep{liu2024llavanext}      & 0.3170          & 0.3192          & 0.2737          & 0.5477          & 0.6293          \\
LLaVA-1.5 \citep{liu2023visualinstructiontuning}       & 0.3228          & 0.3029          & 0.2618          & 0.5625          & 0.6346          \\
RS-LLaVA \citep{bazi2024rs}         & 0.2795          & 0.3094          & 0.2534          & 0.5534          & 0.5604          \\
SPHINX \citep{lin2023sphinx}          & 0.2363          & 0.2052          & 0.1860          & 0.2170          & 0.6451 \\
Ferret \citep{you2023ferret}          & 0.1643          & 0.1173          & 0.1956          & 0.1261          & 0.5615          \\
        \midrule
        GPT-5-mini \citep{openai2025gpt5mini}        & 0.4579          & \underline{0.6613}          & 0.3971 & 0.7294 & \underline{0.8533} \\
        GeoScout-GPT5mini        & \underline{0.4901}          & \textbf{0.7330}          & \textbf{0.5261} & \textbf{0.7728} & \textbf{0.8555} \\

        \bottomrule
    \end{tabular}
    \end{center}
\end{table*}

\textbf{Event Detection:}
Event detection tasks focus on identifying disasters relevant to environmental monitoring and risk management. Although EarthDial achieves the highest performance in this category, \textit{GeoScout-GPT5mini} consistently outperforms its tool-free counterpart. This improvement indicates that iterative inspection and targeted tool use contribute to more reliable event-level classification.

\textbf{Caption Generation:}
Image captioning performance is evaluated using BERTScore. \textit{GeoScout-GPT5mini} yields only marginal gains, suggesting that caption quality is primarily determined by the base model's representational capacity rather than iterative visual reasoning. This result is consistent with the fact that captioning emphasizes holistic semantic description rather than fine-grained verification.

\textbf{Object Localization and Counting:}
This category evaluates the ability to localize and count objects such as buildings, trees, water bodies, vehicles, and aircraft. These tasks are inherently difficult due to heterogeneous scenes, scale variation, and dense object layouts, and are formulated as multiple-choice classification problems.

Prior GeoBench-VLM results show that object counting remains a major failure mode for monolithic VLMs. Both GPT-5-mini and \textit{GeoScout-GPT5mini} achieve competitive performance across counting tasks, with tool augmentation consistently improving over the tool-free baseline. (Figure~\ref{fig:heatmap})

The effect is most pronounced in dense scenes: \textit{GeoScout-GPT5mini} improves building counting by $17.6$ percentage points ($67.95\%$ relative gain), tree counting by $31.8$ pp ($+122.78\%$ relative), and water body counting by $25.9$ pp ($+78.72\%$ relative). Gains are also observed for general aircraft counting ($8.0$ pp, $+17.02\%$ relative) and general vehicle counting ($22.0$ pp, $+78.57\%$ relative). Fine-grained categories such as specific aircraft and specific vehicle counting improve by $12.6$ pp ($+73.68\%$ relative) and $12.7$ pp ($+52.70\%$ relative), respectively, although LLaVA-OneVision remains strongest on specific aircraft counting in absolute terms ($0.357$). Marine debris counting further improves by $10.0$ pp ($+28.57\%$ relative). These results highlight the effectiveness of segmentation-assisted counting for cluttered and overlapping object categories.

\begin{table}[ht]
\caption{Referring expression detection results. We report Precision at IoU thresholds 0.5 and 0.25.}
\label{tab:refexp}
\begin{center}
\begin{tabular}{lcc}
\hline
\textbf{Model} & \textbf{Prec@0.5} & \textbf{Prec@0.25} \\
\hline
Sphinx \citep{lin2023sphinx}        & \textbf{0.3408} & \textbf{0.5289} \\
EarthDial \citep{soni2025earthdial}  & \underline{0.2429} & \underline{0.4139} \\
GeoChat \citep{kuckreja2024geochat}      & 0.1151 & 0.2100 \\
Ferret \citep{you2023ferret}        & 0.0943 & 0.2003 \\
Qwen2-VL \citep{wang2024qwen2vlenhancingvisionlanguagemodels}     & 0.1518 & 0.2524 \\
GPT-4o \citep{hurst2024gpt}         & 0.0087 & 0.0386 \\
LHRS-Nova \citep{li2025lhrs}       & 0.0930 & 0.2423 \\
SkySenseGPT \citep{luo2024skysensegptfinegrainedinstructiontuning} & 0.1082 & 0.3224 \\
\hline
GPT-5-mini \citep{openai2025gpt5mini} & 0.0491    & 0.1631 \\
GeoScout-GPT5mini & 0.0756  & 0.2204  \\
\hline
\end{tabular}
\end{center}
\end{table}

\textbf{Count-Error Analysis:}
Beyond multiple-choice accuracy, we evaluate the underlying integer count predictions using mean absolute error (MAE). The agent first predicts an integer count, which is then mapped to the nearest multiple-choice option for benchmark evaluation. GeoScout-Qwen3 reduces MAE from 3.13 for the tool-free VLM to 1.55, a 50.5\% reduction, while improving counting accuracy from 37.4\% to 53.8\%. These results indicate that the observed accuracy gains stem from more accurate numerical estimates rather than simply benefiting from the nearest-option mapping. Additional MAE results for the counting baselines are provided in Appendix~\ref{app:simple_baselines}.

\textbf{Referring Expression Detection:}
This is a visual grounding task where the model must localize objects in aerial/satellite imagery based on natural language referring expressions. Unlike multiple-choice QA, the model outputs bounding box coordinates rather than selecting an answer.
\textit{GPT-5-mini} and \textit{GeoScout-GPT5mini} show lower performance on this task, whereas Sphinx achieves the highest precision at both IoU thresholds (Table~\ref{tab:refexp}). Nevertheless, \textit{GeoScout-GPT5mini} consistently improves GPT-5-mini's precision, indicating that explicit segmentation and region-level reasoning benefit localization, even in tasks where overall performance remains limited.

\textbf{Temporal Understanding:}
Temporal reasoning tasks evaluate changes across time, which are central to remote sensing analysis. We evaluate five temporal tasks: crop classification, damaged building counting, disaster type classification, farm pond change detection, and land use classification (Table~\ref{tab:temporal_tasks}). \textit{GeoScout-GPT5mini} consistently improves over GPT-5-mini across all tasks, highlighting the benefit of tool-assisted reasoning for modeling temporal changes.

\begin{table*}[ht]
\caption{Performance of vision-language models on temporal geospatial tasks. Evaluation covers crop classification, damaged building counting, disaster type classification, farm pond change detection (CD), and land use classification. Results show that GeoScout-GPT5mini consistently improves GPT-5-mini across all temporal tasks.}
\label{tab:temporal_tasks}
\begin{center}
\small
\begin{tabular}{lccccc}
\toprule
\textbf{Model} & \textbf{\begin{tabular}{@{}c@{}}Crop \\ Cls\end{tabular}} & \textbf{\begin{tabular}{@{}c@{}}Damaged \\ Bldg Cnt\end{tabular}} & \textbf{\begin{tabular}{@{}c@{}}Disaster \\ Cls\end{tabular}} & \textbf{\begin{tabular}{@{}c@{}}Farm \\ Pond CD\end{tabular}} & \textbf{\begin{tabular}{@{}c@{}}Land \\ Use Cls\end{tabular}} \\
\midrule
EarthDial~\citep{soni2025earthdial} & \textbf{0.2182} & 0.4362 & 0.5727 & \underline{0.2105} & 0.6623 \\
GPT-4o~\citep{hurst2024gpt} & \underline{0.1818} & \textbf{0.5667} & \underline{0.6300} & 0.1711 & 0.6525 \\
LLaVA-OneVision~\citep{li2024llava} & 0.1455 & 0.4810 & 0.4537 & 0.1842 & 0.5869 \\
Qwen2-VL~\citep{wang2024qwen2vlenhancingvisionlanguagemodels} & 0.1091 & \underline{0.5000} & 0.5991 & 0.1974 & 0.5967 \\
\midrule
GPT-5-mini~\citep{openai2025gpt5mini} & 0.0909 & 0.3095 & 0.5991 & 0.1600 & \underline{0.7180} \\
GeoScout-GPT5mini & 0.1636 & 0.4459 & \textbf{0.6388} & \textbf{0.2500} & \textbf{0.7705} \\
\bottomrule
\end{tabular}
\end{center}
\end{table*}

Despite these gains, absolute performance remains low for crop classification and farm pond change detection, indicating persistent challenges in capturing long-term temporal dependencies. These results suggest that current VLM-based approaches are insufficient for complex temporal reasoning and motivate future work on stronger temporal modeling mechanisms.

\subsection{Accuracy--Latency Trade-off in Tool-Augmented Geospatial Reasoning}

While \textit{GeoScout-Agent} improves accuracy over single-pass inference, these gains come at the cost of additional computation. Tool-augmented inference requires iterative perception, state accumulation, and external module invocation, increasing end-to-end response time. Empirically, \textit{GeoScout-GPT5mini} requires an average of $4.30$ seconds per sample, compared to $0.90$ seconds for the tool-free baseline. Tool-augmented inference also increases token consumption, using an average of $1,884$ total tokens per interaction versus $779$ without tools, corresponding to a $2.42\times$ increase. This additional cost is primarily attributable to maintaining the agent state, incorporating intermediate tool outputs, and supporting iterative reasoning. On average, \textit{GeoScout-GPT5mini} invokes $2.79$ tools per sample, indicating that its performance gains arise from selective rather than exhaustive tool usage.

The tool usage rates were $86\%$ for SAM3, $64\%$ for zoom, $18\%$ for DINOv3, $12\%$ for sharpening, and $9\%$ for code execution. These statistics suggest that the agent relies primarily on a small subset of perception tools while invoking more specialized operations only when required.

From a deployment perspective, these computational overheads are most appropriate for accuracy-critical Earth observation workflows, where improved predictions on challenging samples outweigh the cost of additional inference. Representative applications include disaster assessment, infrastructure monitoring, environmental auditing, and humanitarian mapping, where manual verification is already expensive and modest improvements in counting or classification accuracy can have meaningful downstream impact. In contrast, large-scale bulk inference over millions of images would require additional optimization, such as caching or adaptive routing policies, to reduce computational cost. Consequently, we view \textit{GeoScout-Agent} as most suitable for analyst-in-the-loop and other accuracy-sensitive Earth observation pipelines.

\subsection{Generality Across Base Models}
To demonstrate the generality of our framework, we have conducted additional experiments using Qwen3-VL-30B-A3B-Instruct as the base orchestrator. The agentic framework yields an overall improvement from $41.2\%$ to $\textbf{55.4} \pm \textbf{1.4}\%$ (absolute gain of $14.2$ percentage points) when applied to Qwen3-VL, with particularly large gains in counting tasks: general aircraft counting improves from $32.3\%$ to $61.9\%$ ($+29.6$ pp, $+91.64\%$ relative), general vehicle counting from $31.3\%$ to $57.9\%$ ($+26.6$ pp, $+84.98\%$ relative), and trees counting from $41.7\%$ to $58.2\%$ ($+16.5$ pp, $+39.57\%$ relative).

In contrast, classification gains are not uniform across tasks. For example, Crop Type Classification achieves $23.6 \pm 5.8\%$, which is close to the 20\% chance level for this five-class task and falls within the observed run-to-run variability. Accordingly, we do not claim an established improvement for this task.

These results confirm that the performance benefits of our iterative perception-action loop generalize across different base models and are not specific to GPT-5-mini. Complete per-task accuracy results for GeoScout-Qwen3, together with run-to-run variability across four independent runs, are provided in Appendix~\ref{app:qwen_results}.

\begin{figure}[t]
    \centering
    \includegraphics[width=0.7\columnwidth,
        alt={Counting accuracy by object count. The GeoScout-GPT5mini line is above the GPT-5-mini line in all seven ranges and peaks at 10 to 20 objects.}]{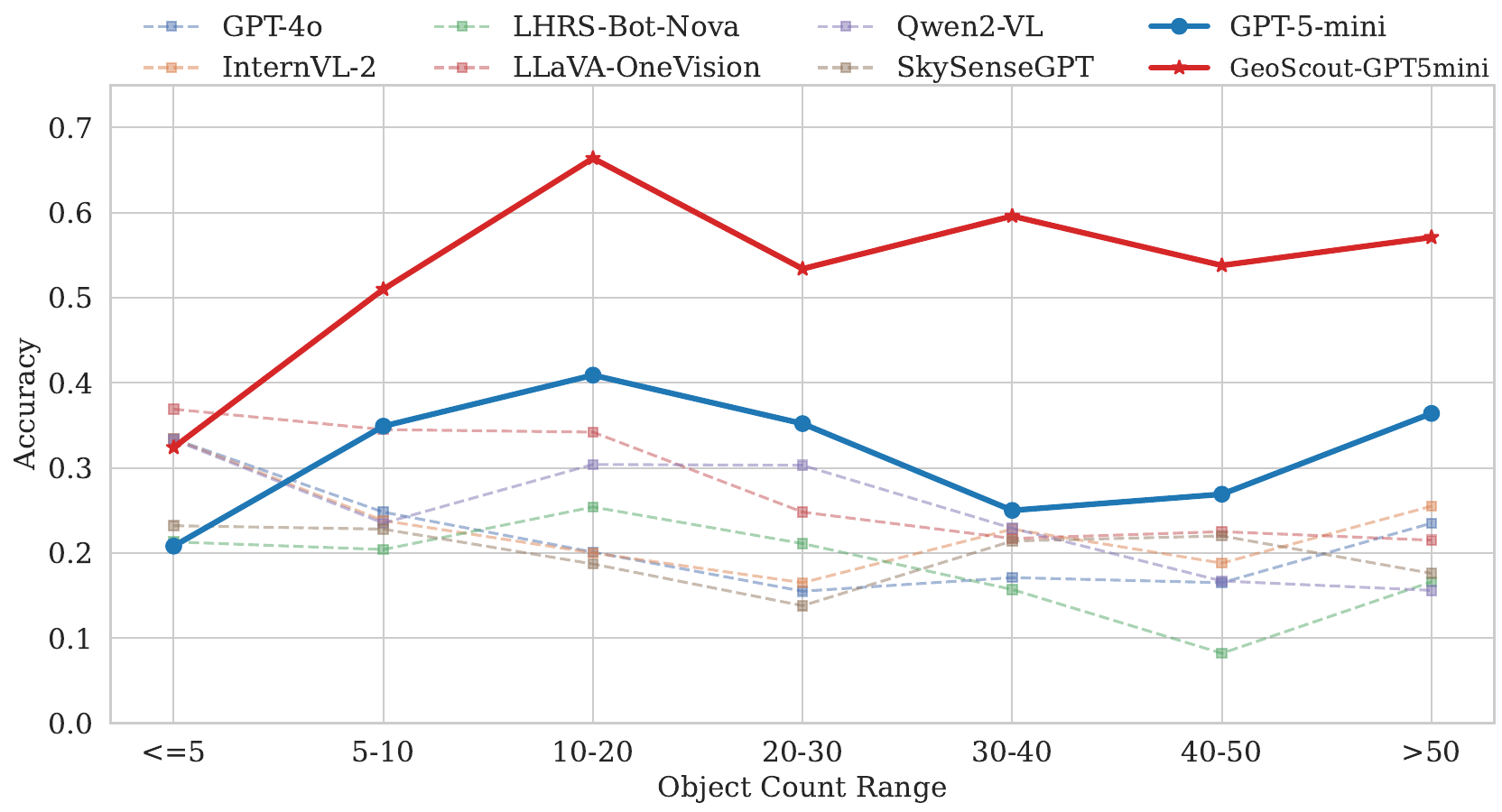}
    \caption{Object Density vs. Counting Accuracy.}
    \label{fig:accuracyvscount}
\end{figure}

\subsection{Qualitative Case Study}

We present a representative qualitative example involving dense vehicle counting in satellite imagery. As shown in Fig.~\ref{fig:gpt5miniwithouttool}, the tool-free model produces a coherent explanation but miscounts due to occlusion and tightly packed objects. In contrast, Fig.~\ref{fig:gpt5miniwithtool} illustrates how tool use enables region refinement, instance separation, and verification through zoomed inspection, with \textit{GeoScout-Agent} producing the correct count and demonstrating how multi-step perception and targeted visual analysis address failure modes of single-pass inference.

\subsection{Comparison with Agentic Baselines}

To position GeoScout-Agent relative to recent tool-augmented EO systems, we evaluate three publicly available agentic frameworks on a 850-sample subset of GeoBench-VLM (50 samples per task $\times$ 17 tasks): ZoomEarth \citep{liu2025zoomearthactiveperceptionultrahighresolution}, ZoomSearch \citep{zhou2025lookmatterstrainingfreeultrahr}, and Earth-Agent \citep{feng2026earthagentunlockinglandscapeearth}. For model-agnostic methods (ZoomSearch and Earth-Agent), we use the same Qwen3-VL-30B-A3B-Instruct backbone as GeoScout-Qwen3 to ensure a fair comparison; ZoomEarth is evaluated using the authors' released ZoomEarth-3B checkpoint. Results are reported in Table~\ref{tab:agentic_baselines}

\begin{table}[ht]
\centering
\caption{Macro-average accuracy of agentic EO systems on the GeoBench-VLM
single-image subset (850 samples). Model-agnostic baselines use the same
Qwen3-VL-30B-A3B-Instruct backbone for a fair comparison; ZoomEarth is evaluated
using the authors' released ZoomEarth-3B checkpoint.}
\vspace{2.25pt}
\label{tab:agentic_baselines}
\begin{tabular}{lcc}
\toprule
\textbf{Model} & \textbf{Backbone} & \textbf{Overall Acc. (\%)} \\
\midrule
Earth-Agent    & Qwen3-VL-30B-A3B-Instruct & 23.8 \\
ZoomEarth      & ZoomEarth-3B      & 29.2 \\
ZoomSearch     & Qwen3-VL-30B-A3B-Instruct & 42.6 \\
\textbf{GeoScout-Qwen3} & \textbf{Qwen3-VL-30B-A3B} & \textbf{55.4} \\
\bottomrule
\end{tabular}
\end{table}

GeoScout-Qwen3 achieves the highest overall accuracy (55.4\%), outperforming the strongest external agent, ZoomSearch, by 12.5 percentage points. These comparisons should be interpreted in the context of the released implementations. ZoomEarth is evaluated using the authors' released 3B checkpoint, while the remaining methods use the Qwen3-VL-30B-A3B-Instruct backbone. Earth-Agent is evaluated using its publicly released implementation, which is tailored to its target benchmark rather than GeoBench-VLM. In addition, ZoomEarth's two-stage crop-and-zoom mechanism was activated on only 48 of the 850 GeoBench-VLM samples.

\begin{figure}[t]
    \centering
    \includegraphics[width=0.75\columnwidth,
        alt={Paired bars for six models show lower crop classification accuracy and higher land use classification accuracy with multiple timestamps. Disaster classification results vary by model.}]{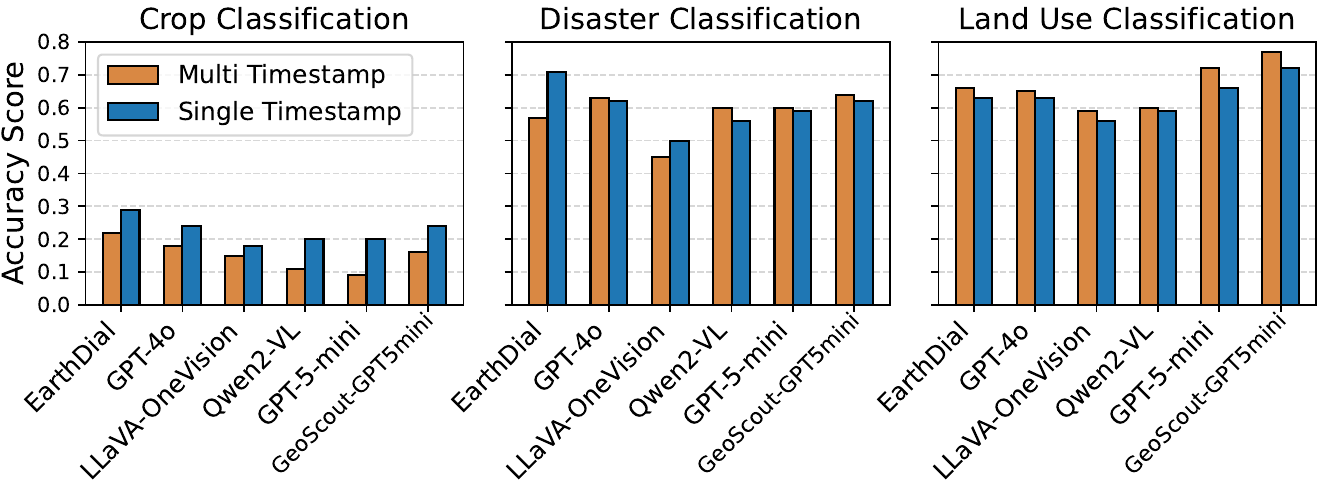}
    \caption{Single- versus multi-temporal performance comparison across crop classification, disaster classification, and land use classification tasks.}
    \label{fig:singlevstemporal}
\end{figure}

\section{Ablation and Diagnostic Analysis}

\textbf{Counting Accuracy as a Function of Object Density:}
Figure~\ref{fig:accuracyvscount} analyzes counting accuracy across object density regimes, from sparse scenes ($\leq 5$ objects) to highly dense scenes ($>50$ objects). Most baseline models exhibit sharp performance degradation as density increases, particularly beyond $20$ objects, reflecting challenges due to occlusion, overlap, and instance ambiguity under single-pass inference. Although GPT-5-mini is more stable than other baselines, its accuracy still declines in high-density settings.

In contrast, \textit{GeoScout-GPT5mini} achieves consistently higher accuracy across all density ranges, with the largest gains in medium and high-density regimes. These results suggest that iterative zooming, instance separation, and verification contribute to reliable counting as scene complexity increases, directly mitigating a core limitation of monolithic VLMs.

\begin{figure}[ht]
    \centering
    \includegraphics[width=0.5\columnwidth,
        alt={A scatter plot compares detection precision at an overlap threshold of 0.5 across ten models. Large objects have the highest precision for each model.}]{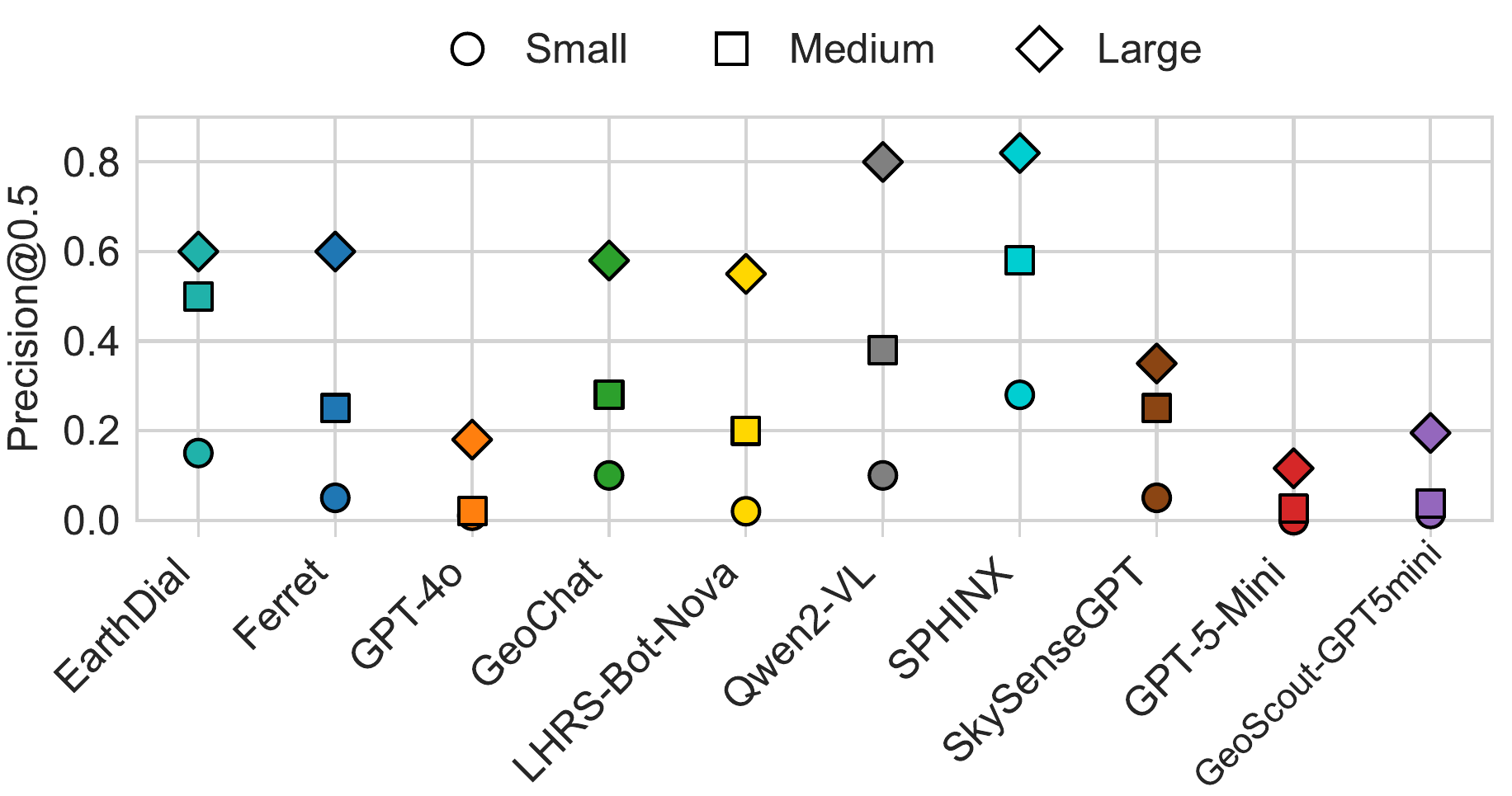}
    \caption{Performance comparison of different models on
Referring Expression Detection
across various object sizes}
    \label{fig:refdetbox}
\end{figure}

\textbf{Single vs.\ Multi-Temporal Data:}
Figure~\ref{fig:singlevstemporal} compares single- and multi-temporal performance for crop, disaster, and land use classification. Multi-temporal inputs reduce accuracy for crop classification across most models, including GPT-5-mini, indicating that temporal variability introduces noise without explicit alignment. In contrast, disaster classification benefits from pre- and post-event observations, while land use classification shows consistent gains due to temporal stability. When combined, multi-temporal inputs and \textit{GeoScout-GPT5mini} yield compounding improvements for temporally informative tasks.

\textbf{Effect of Object Size on Referring Expression Detection:}
Figure~\ref{fig:refdetbox} presents referring expression detection performance across object sizes. GPT-5-mini performs poorly across all regimes, revealing limitations in fine-grained localization. Tool augmentation offers only marginal gains, particularly for large objects, suggesting that failures primarily arise from representational and grounding limitations rather than insufficient visual resolution.

\textbf{High-Resolution Zoom Baseline:} To verify that these gains do not arise simply from exposing the model to more pixels, we additionally compare against a passive high-resolution baseline in which GPT-5-mini receives all inputs at $4\times$ interpolated resolution, but without any iterative tool use. This baseline produces virtually no overall improvement over the standard single-pass setting (0.520 vs.\ 0.521), whereas \textit{GeoScout-GPT5mini} reaches 0.610. These results suggest that the improvement cannot be explained by higher resolution alone, but from adaptive evidence gathering: the agent decides when to zoom, where to inspect, and how to use intermediate observations to refine its prediction. Full task-wise results are reported in Table~\ref{tab:ablation_highres} in Appendix~\ref{zoom}.

\textbf{Component-Level Ablation:}
To quantify the contribution of individual components within the deployed agent, we conduct leave-one-out ablations across all 17 GeoBench-VLM tasks using GeoScout-Qwen3. The results reveal that component utility is strongly task-dependent. Iterative refinement and the learned tool-selection policy provide the largest overall contributions, with their removal reducing aggregate performance by 3.5 and 3.3 percentage points, respectively. The learned policy is particularly important for counting tasks, where its removal reduces performance by 6.8 pp, while removing adaptive zoom results in a 3.0 pp reduction. In contrast, individual perception tools exhibit heterogeneous effects across tasks: removing DINOv3 improves Aircraft Type Classification accuracy by 10.0 pp but reduces Tree Health Assessment by 10.3 pp. Similarly, removing the learned tool-selection policy reduces performance on dense counting tasks, including General Vehicle Counting, Specific Vehicle Counting, and Trees Counting, by 20.7, 20.5, and 14.1 pp, respectively. These results show that aggregate ablations can obscure substantial task-specific variation in tool utility. Complete per-task results and experimental details are provided in Appendix~\ref{app:component_analysis}.

\textbf{Run-to-Run Variability:}
To assess robustness to stochastic inference, we evaluate GeoScout-Qwen3 over four independent runs. Performance remains stable across both counting tasks ($54.2 \pm 0.6$\%) and non-counting classification tasks ($55.8 \pm 1.3$\%), indicating that the observed performance trends are larger than the measured run-to-run variability. Detailed per-task results are provided in Appendix~\ref{app:qwen_results}.

\section{Conclusion}

Earth observation requires reasoning systems that extend beyond passive visual recognition to support iterative, verifiable analysis of complex geospatial scenes, as many failures on GeoBench-VLM stem from the limitations of single-pass inference rather than model capacity alone. We introduced the \textit{GeoScout-Agent} framework, a tool-augmented architecture that enables iterative perception through adaptive image inspection, local refinement, and explicit verification. Our analysis shows that the observed gains on classification tasks arise primarily from iterative refinement, while individual perception tools provide task-dependent benefits, with the learned tool-selection policy contributing most strongly on counting tasks. Across GeoBench-VLM, this agentic formulation consistently outperforms its corresponding tool-free baseline, with the largest gains observed in object counting. Improvements are also observed in scene understanding, object classification, and temporal analysis, while fine-grained localization and referring expression grounding remain challenging. Overall, our results demonstrate that combining iterative refinement with adaptive tool use is an effective strategy for improving geospatial reasoning beyond single-pass VLM inference, while highlighting opportunities for future work on stronger temporal reasoning, spatial grounding, and more efficient tool orchestration for Earth observation applications.

\section{Limitations}
The evaluation is limited to the vision-language models considered in this work and does not include substantially larger open-source or proprietary frontier models. Consequently, our findings establish the effectiveness of tool-augmented reasoning for the evaluated models, while future work should investigate how the proposed framework scales to larger foundation models. Additionally, repeated evaluations are reported for the primary \textit{GeoScout-Qwen3} configuration, whereas exhaustive multi-run evaluations across all models and ablation settings were beyond the scope of this study.
GeoBench-VLM additionally converts multispectral and SAR imagery to RGB before evaluation, so all compared methods operate under the same modality constraints. Supporting native multispectral or SAR imagery would require vision encoders designed for these modalities, which falls outside the scope of the evaluated framework and remains an important direction for future work.

\section{Future Work}
Future work could extend evaluations beyond final answer correctness to assess the quality of intermediate reasoning steps. Leveraging recent agentic benchmarks, such as ThinkGeo\citep{shabbir2025thinkgeo}, GTA\citep{wang2024gtabenchmarkgeneraltool}, and GAIA\citep{mialon2023gaiabenchmarkgeneralai}, to measure fine-grained metrics like tool selection accuracy and argument formatting, allowing for a more precise diagnosis of planning versus perception failures. Furthermore, future research should also strengthen temporal modeling for dynamic scenes and improve fine-grained spatial grounding through multi-scale or native-resolution architectures to better handle small objects and dense regions.

\subsubsection*{Acknowledgments} The authors gratefully acknowledge Lambda for providing cloud computing credits that supported the experiments presented in this work.

\bibliographystyle{tmlr}
\bibliography{main}

\appendix

\section{GeoScout-Qwen3: Full Results and Variability}
\label{app:qwen_results}
To demonstrate that the performance gains of GeoScout-Agent generalize beyond GPT-5-mini, we evaluate the framework with Qwen3-VL-30B-A3B-Instruct as the base orchestrator. Table~\ref{tab:qwen_pertask} reports per-task accuracy for both the tool-free Qwen3-VL baseline and GeoScout-Qwen3 across all 17 GeoBench-VLM tasks. The framework yields a consistent overall improvement from 41.2\% to 55.4\%, with the largest absolute gains in counting tasks. GeoScout-Qwen3 invokes an average of 2.01 tools per sample, demonstrating that these improvements are achieved with selective rather than exhaustive tool use. Run-to-run variability across four independent runs is also reported in Table~\ref{tab:qwen_pertask}, confirming that the observed improvements exceed the measured run-to-run variability.

\begin{table}[ht]
\centering
\caption{Per-task accuracy of GeoScout-Qwen3 versus the tool-free
Qwen3-VL-30B-A3B-Instruct baseline across all 17 GeoBench-VLM tasks.}
\vspace{2.25pt}
\label{tab:qwen_pertask}
\begin{tabular}{lcc}
\toprule
\textbf{Task} & \textbf{Qwen3-VL (tool-free)} & \textbf{GeoScout-Qwen3} \\
\midrule
\multicolumn{3}{l}{\textit{Classification Tasks}} \\
Aircraft Type Classification     & 49.0 & \textbf{70.3} $\pm$ 3.4 \\
Crop Type Classification         & 21.8 & \textbf{23.6} $\pm$ 5.8 \\
Disaster Type Classification     & 58.8 & \textbf{61.2} $\pm$ 2.8 \\
Fire Risk Assessment             & 19.2 & \textbf{28.5} $\pm$ 2.1 \\
Land Use Classification          & 54.7 & \textbf{68.5} $\pm$ 2.6 \\
Scene Classification             & 79.8 & \textbf{85.9} $\pm$ 2.2 \\
Ship Type Classification         & 29.8 & \textbf{43.2} $\pm$ 1.9 \\
Spatial Relation Classification  & 58.7 & \textbf{67.9} $\pm$ 1.5 \\
Tree Health Assessment           & 44.6 & \textbf{53.2} $\pm$ 1.5 \\
\midrule
\multicolumn{3}{l}{\textit{Counting Tasks}} \\
Building Counting                & 41.4 & \textbf{52.8} $\pm$ 1.1 \\
General Aircraft Counting        & 32.3 & \textbf{61.9} $\pm$ 3.9 \\
General Vehicle Counting         & 31.3 & \textbf{57.9} $\pm$ 1.3 \\
Marine Debris Counting           & 24.0 & \textbf{28.8} $\pm$ 1.6 \\
Specific Aircraft Counting       & 21.6 & \textbf{47.6} $\pm$ 1.3 \\
Specific Vehicle Counting        & 27.7 & \textbf{55.8} $\pm$ 1.3 \\
Trees Counting                   & 41.7 & \textbf{58.2} $\pm$ 2.7 \\
Water Bodies Counting            & 63.5 & \textbf{76.8} $\pm$ 1.5 \\
\midrule
\textbf{Overall}         & 41.2 & \textbf{55.4} $\pm$ 1.4 \\
\bottomrule
\end{tabular}
\end{table}
\section{Component-Level Ablation and Diagnostic Analysis}

This appendix provides additional analyses of the proposed framework. We first present a comprehensive leave-one-out ablation to quantify the contribution of each component across all 17 GeoBench-VLM tasks. We then analyze tool invocation patterns and conclude with standalone diagnostic evaluations that characterize the behavior of individual tools in isolation.

\subsection{Full Task-Wise Leave-One-Out Ablation}
\subsubsection{Leave-One-Out Ablation}
\label{app:component_analysis}
To provide a fine-grained analysis of component contributions, we conduct a per-task leave-one-out ablation across all 17 GeoBench-VLM tasks, yielding a $17 \times 7$ matrix with one row per task and one column per ablated component. All ablations use Qwen3-VL-30B-A3B-Instruct as the base orchestrator. Each entry reports the change in accuracy after removing a single component from the full GeoScout-Qwen3 pipeline ($\Delta = \text{ablated} - \text{full}$, in percentage points), where negative values indicate that the removed component contributes \textbf{positively} to performance. Since inference uses a non-zero temperature of 0.3, the ablation runs exhibit stochastic run-to-run variation. Each leave-one-out configuration is evaluated with a single run, whereas the full-agent baseline is averaged over four independent runs. Consequently, small accuracy differences should be interpreted in the context of the reported run-to-run variability, while larger changes are more indicative of the contribution of the ablated component.

\newcommand{\gc}[1]{\textcolor{gray}{#1}}

\begin{table*}
\centering
\caption{Per-task leave-one-out ablation results across all 17 GeoBench-VLM tasks using Qwen3-VL-30B-A3B-Instruct as the base orchestrator. Each entry reports the change in accuracy after removing the corresponding component from the full GeoScout-Qwen3 pipeline ($\Delta = \text{ablated} - \text{full}$, in percentage points). Negative values indicate that the removed component contributes positively to performance. Greyed values denote changes that are not statistically significant (i.e., $|\Delta| < 2\sigma$, where $\sigma$ is the per-task accuracy standard deviation reported in Table~\ref{tab:qwen_pertask}).}
\label{tab:full_taskwise_ablation}
\vspace{2.25pt}
\resizebox{\textwidth}{!}{%
\begin{tabular}{lrrrrrrr}
\toprule
\textbf{Task} & \textbf{Zoom} & \textbf{Iter-refine} & \textbf{Learned-policy} & \textbf{Code-exec} & \textbf{SAM3} & \textbf{DINOv3} & \textbf{Sharpen} \\
\midrule
Aircraft Type Cls          & \gc{+2.9}  & \gc{-6.5}  & \gc{+6.5}  & \gc{+2.9} & +7.7  & +10.0 & \gc{-1.8} \\
Crop Type Cls              & \gc{+1.4}  & \gc{+8.6}  & \gc{-0.5}  & \gc{+3.2} & \gc{+8.6}  & \gc{+1.4}  & \gc{+5.0} \\
Disaster Type Cls          & +7.4  & -9.1  & \gc{+1.5}  & \gc{-2.1} & \gc{+5.0}  & \gc{+1.5}  & \gc{+2.7} \\
Fire Risk Assessment       & \gc{+0.6}  & \gc{+0.6}  & \gc{+0.6}  & \gc{+0.6} & \gc{-2.9}  & \gc{-1.8}  & -6.5 \\
Land Use Cls               & \gc{+0.6}  & -7.7  & -5.3  & \gc{+1.8} & +7.7  & -5.3  & \gc{+1.8} \\
Scene Cls                  & \gc{+1.2}  & \gc{-2.4}  & \gc{0.0}   & +5.9 & \gc{+3.5}  & \gc{+1.2}  & \gc{+1.2} \\
Ship Type Cls              & -4.4  & \gc{+3.8}  & \gc{+0.3}  & -6.8 & \gc{+0.3}  & -6.8  & \gc{+0.3} \\
Spatial Relation Cls       & \gc{+1.5}  & \gc{-0.2}  & \gc{+1.5}  & \gc{+0.3} & +8.9  & \gc{+2.7}  & \gc{+0.3} \\
Tree Health Assessment     & -5.6  & -16.2 & -6.8  & \gc{-0.9} & \gc{+1.5}  & -10.3 & -3.2 \\
\midrule
Building Counting          & \gc{+1.8}  & -8.9  & -2.4  & -4.1 & -8.1  & \gc{-0.4}  & \gc{+1.8} \\
General Aircraft Counting  & +8.0  & \gc{+2.0}  & \gc{+4.0}  & \gc{+5.0} & \gc{+6.0}  & \gc{+1.0}  & +14.0 \\
General Vehicle Counting   & -8.0  & -3.2  & -20.7 & \gc{-1.3} & \gc{-1.2}  & \gc{-2.0}  & -6.7 \\
Marine Debris Counting     & \gc{+1.0}  & +9.0  & -5.0  & +6.0 & +8.0  & +8.0  & +4.0 \\
Specific Aircraft Counting & -11.2 & -6.4  & -2.9  & \gc{-0.7} & -5.0  & -4.3  & +7.9 \\
Specific Vehicle Counting  & -10.7 & -4.0  & -20.5 & -4.0 & \gc{+2.2}  & \gc{-0.9}  & -5.4 \\
Trees Counting              & \gc{-2.4}  & \gc{-1.5}  & -14.1 & \gc{-1.2} & \gc{+4.6}  & +5.6  & \gc{+2.4} \\
Water Bodies Counting       & \gc{-2.4}  & -17.1 & +7.1  & -8.2 & -13.0 & \gc{-1.7}  & -3.5 \\
\midrule
\textbf{Macro (classification, 9)} & +0.6 & -3.2 & -0.3 & +0.6 & +4.5 & -0.8 & 0.0 \\
\textbf{Macro (counting, 8)}       & -3.0 & -3.8 & -6.8 & -1.1 & -0.8 & +0.7 & +1.8 \\
\textbf{Macro (all 17)}            & -1.1 & -3.5 & -3.3 & -0.2 & +2.0 & -0.1 & +0.8 \\
\bottomrule
\end{tabular}%
}
\end{table*}

Table~\ref{tab:full_taskwise_ablation} reports the full per-task leave-one-out analysis
as a $17 \times 7$ matrix. Each entry is the change in accuracy (percentage
points) after removing a single component from the full GeoScout-Qwen3
pipeline. Cells whose absolute value falls below twice the
corresponding task-level standard deviation (from Table~\ref{tab:qwen_pertask})
are greyed out and should not be interpreted as causal effects.
At the aggregate level, iterative refinement ($-3.2$ pp on classification,
$-3.8$ pp on counting) and the learned tool-selection policy ($-0.3$ pp on
classification, $-6.8$ pp on counting) provide the largest contributions,
with the policy's benefit concentrated on dense counting tasks: General
Vehicle Counting ($-20.7$ pp), Specific Vehicle Counting ($-20.5$ pp), and
Trees Counting ($-14.1$ pp). Adaptive zoom contributes modestly overall
($-1.1$ pp macro), with its benefit similarly concentrated on counting tasks.
Several cells in the matrix show that removing a component \emph{improves}
performance. These negative contributions arise from distinct mechanisms.
For task-tool mismatch, SAM3 successfully delineates field boundaries in
Crop Type Classification, but these masks encode geometric rather than
spectral or textural information; the latter are the primary discriminative
cues for crop type, and imperfect masks can partially occlude the underlying
image. For imperfect intermediate outputs, SAM3 occasionally segments
aircraft shadows as independent objects in counting tasks, causing the
orchestrator to interpret shadows as additional instances. When the
orchestrator places excessive confidence in such imperfect outputs rather
than cross-checking against the original image, errors propagate directly
to the final prediction. Finally, several apparent negative contributions
are attributable to run-to-run variance rather than causal tool effects.
For example, DINOv3 was invoked on only 4.4\% of Aircraft Type
Classification samples and Sharpening on only 6.0\% of General Aircraft
Counting samples (Table~\ref{tab:tool_usage}); removing either tool cannot mechanistically move accuracy
by $\pm$10--14 pp, and the observed shifts arise from temperature-induced
flips on samples where the tool was not invoked. These cells are greyed out
in the table.

\subsubsection{Per-Task Tool Invocation Statistics}
\label{app:tool_usage}

Table~\ref{tab:tool_usage} reports per-task tool invocation rates for
GeoScout-Qwen3 across all 17 GeoBench-VLM tasks. Each entry denotes the
percentage of samples in that task for which the corresponding tool was
called at least once during the agent's reasoning loop.

\begin{table}[ht]
\centering
\caption{Per-task tool invocation rates (\%) and average number of tool
calls per sample for GeoScout-Qwen3. ``Any'' denotes the percentage of
samples where at least one tool was invoked.}
\label{tab:tool_usage}
\vspace{2.25pt}
\resizebox{\textwidth}{!}{%
\begin{tabular}{lrrrrrrrr}
\toprule
\textbf{Task} & \textbf{N} & \textbf{Zoom} & \textbf{Sharpen}
& \textbf{SAM3} & \textbf{DINOv3} & \textbf{Code}
& \textbf{Any} & \textbf{Avg Calls} \\
\midrule
\multicolumn{9}{l}{\textit{Classification Tasks}} \\
Aircraft Type Classification    & 340   & 86.2 & 20.0 & 40.6 & 4.4  & 6.5  & 87.1  & 1.70 \\
Crop Type Classification        & 220   & 83.2 & 63.6 & 63.6 & 20.9 & 6.4  & 90.5  & 2.44 \\
Disaster Type Classification    & 340   & 78.2 & 33.8 & 53.2 & 28.2 & 7.6  & 84.7  & 2.16 \\
Fire Risk Assessment            & 340   & 61.2 & 42.9 & 54.4 & 26.8 & 8.8  & 77.6  & 2.00 \\
Land Use Classification         & 340   & 57.1 & 6.8  & 45.6 & 29.4 & 0.9  & 62.1  & 1.48 \\
Scene Classification            & 340   & 42.1 & 7.4  & 34.4 & 17.4 & 2.4  & 50.0  & 1.05 \\
Ship Type Classification        & 340   & 68.2 & 9.4  & 52.1 & 8.2  & 6.8  & 70.0  & 1.58 \\
Spatial Relation Classification & 340   & 89.7 & 1.2  & 51.5 & 3.5  & 10.3 & 89.7  & 2.25 \\
Tree Health Assessment          & 340   & 77.6 & 25.0 & 91.5 & 29.4 & 8.2  & 98.5  & 2.82 \\
\midrule
\multicolumn{9}{l}{\textit{Counting Tasks}} \\
Building Counting               & 170   & 67.6 & 17.6 & 85.9 & 25.9 & 12.9 & 98.2  & 2.47 \\
General Aircraft Counting       & 100   & 40.0 & 6.0  & 89.0 & 0.0  & 7.0  & 100.0 & 1.66 \\
General Vehicle Counting        & 150   & 52.0 & 5.3  & 92.7 & 2.7  & 25.3 & 98.0  & 2.26 \\
Marine Debris Counting          & 100   & 88.0 & 56.0 & 59.0 & 30.0 & 3.0  & 95.0  & 2.46 \\
Specific Aircraft Counting      & 140   & 58.6 & 5.7  & 88.6 & 6.4  & 2.9  & 100.0 & 1.99 \\
Specific Vehicle Counting       & 224   & 67.9 & 2.2  & 92.9 & 7.1  & 4.0  & 100.0 & 2.23 \\
Trees Counting                  & 85    & 71.8 & 7.1  & 89.4 & 38.8 & 11.8 & 98.8  & 2.64 \\
Water Bodies Counting           & 85    & 67.1 & 9.4  & 77.6 & 57.6 & 3.5  & 98.8  & 2.46 \\
\midrule
Classification (weighted avg)          & 2,940 & 71.0 & 21.7 & 53.7 & 18.6 & 6.4  & 78.4  & 1.92 \\
Counting (weighted avg)                & 1,054 & 63.9 & 12.0 & 86.1 & 17.5 & 9.1  & 98.8  & 2.26 \\
\textbf{All tasks}              & \textbf{3,994} & \textbf{69.1} & \textbf{19.2} & \textbf{62.3} & \textbf{18.3} & \textbf{7.1} & \textbf{83.8} & \textbf{2.01} \\
\bottomrule
\end{tabular}}
\end{table}

The statistics reveal meaningful task-dependent tool selection alongside
an important limitation. SAM3 is invoked on 86.1\% of counting samples
compared with 53.7\% of classification samples, indicating that the
controller exhibits coarse category-level tool selection rather than
invoking segmentation uniformly. Zoom is similarly prevalent across both
categories. At the same time, any tool is invoked on 98.8\% of counting
samples and 78.4\% of classification samples, indicating that the
controller rarely abstains from tool use entirely. This may partly reflect that unnecessary segmentation masks or detection overlays may introduce irrelevant visual information or partially obscure fine-grained cues required for category recognition. This interpretation is
consistent with the near-zero aggregate contribution of the learned
tool-selection policy on classification tasks ($-0.3$ pp) in contrast to
its substantially larger contribution on counting tasks ($-6.8$ pp,
Table~\ref{tab:full_taskwise_ablation}). Future work can further explore tool-use abstention and policy calibration for classification tasks.

\subsection{Standalone Tool Diagnostics}
\label{Isolated-Tool-Diagnostics}
We additionally evaluate DINOv3, SAM3, zoom and code execution under specific standalone protocols, without coordinated tool use or multi-step reasoning. These isolated analyses are intended as additional diagnostic evaluations rather than estimates of the general standalone capabilities of the underlying models.
\subsubsection{SAM3 Tool}
SAM3\footnote{\url{https://huggingface.co/facebook/sam3}} is a foundation segmentation model that produces high-quality, zero-shot object masks across diverse visual domains without task-specific training.

To study SAM3 in isolation, we apply SAM3 to all counting tasks in the single MCQ subset. For each task, the object category is extracted from the question prompt and provided as text input to SAM3 (e.g., ``How many pickup trucks are there in the image?'' $\rightarrow$ \textit{pickup trucks}). SAM3 produces segmentation masks for the queried category, and the total number of segmented instances is taken as the predicted count. For multiple-choice evaluation, the option closest to this predicted count is selected; if two options are equally distant, one is chosen at random. The resulting per-task and overall performance is summarized in Table~\ref{tab:sam3_counting}.

\begin{table}[ht]
\caption{Standalone SAM3 diagnostic evaluation on counting tasks.}
\label{tab:sam3_counting}
\begin{center}
\begin{tabular}{lccc}
\hline
Task & Correct & Total & Accuracy (\%) \\
\hline
Building Counting & 44 & 170 & 25.88 \\
General Aircraft Counting & 55 & 100 & 55.00 \\
General Vehicle Counting & 81 & 150 & 54.00 \\
Marine Debris Counting & 17 & 100 & 17.00 \\
Specific Aircraft Type Counting & 38 & 140 & 27.14 \\
Specific Vehicle Type Counting & 23 & 224 & 10.27 \\
Trees Counting & 8 & 85 & 9.41 \\
Water Bodies Counting & 43 & 85 & 50.59 \\
\hline
Overall & 309 & 1054 & 29.32 \\
\hline
\end{tabular}

\end{center}
\end{table}

While SAM3 demonstrates strong zero-shot segmentation capabilities in general vision tasks, its standalone application to remote sensing counting tasks reveals critical limitations. Single-step segmentation without iterative verification suffers from three recurring failure modes: adjacent instances being merged into a single mask, object shadows being falsely segmented as separate instances, and irrelevant background regions being spuriously classified as target objects. These errors compound in dense and cluttered satellite scenes, resulting in an overall counting accuracy of only 29.32\% (Table~\ref{tab:sam3_counting}). These results illustrate the limitations of applying SAM3 in isolation under this standalone evaluation protocol and motivate the use of coordinated iterative reasoning within GeoScout-Agent.

\subsubsection{DINOv3 Tool}

DINOv3 provides unsupervised, class-agnostic object detection by leveraging self-supervised vision transformer representations. The module extracts dense patch-level features from a DINOv3 checkpoint pretrained on satellite imagery (DINOv3-ViT-L/16, 493M parameters\footnote{\url{https://huggingface.co/facebook/DINOv3-vitl16-pretrain-sat493m}}).

Images are resized so that the shortest edge is \(518\) pixels before passing through the backbone, and the resulting patch tokens are reshaped into a spatial grid of feature vectors (patch size of \(14 \times 14\) pixels per patch). We perform unsupervised region discovery by \(L_2\)-normalizing these patch features and clustering them with K-means (fixed \(K=4\) clusters). The background cluster is identified heuristically as the cluster containing the largest number of patches, under the assumption that background regions dominate the image spatially. The remaining \(K-1\) clusters are treated as candidate object regions, we generate binary masks, upsample them to the original image resolution, extract contours, and compute bounding rectangles.

For referring expression detection, evaluation is performed using standard intersection-over-union (IoU) based metrics. The detector produces multiple candidate bounding boxes per image. For each ground-truth box, IoU is computed against all predicted boxes, and the maximum IoU is retained as the score for that ground truth. Mean IoU is then reported as the average of these per-ground-truth maximum IoUs. Under this standalone protocol, DINOv3 achieves a mean IoU of \(8.5\%\).

Although DINOv3 provides robust unsupervised feature representations, its standalone deployment as an object detector struggles significantly with the fine-grained localization demands of remote sensing imagery. The K-means clustering approach produces bounding boxes with very low IoU scores even when selecting the best-matched prediction per ground truth. This poor spatial precision stems from DINOv3's class-agnostic clustering being ill-suited to distinguishing small, densely packed objects from visually similar background regions at satellite resolution. With a mean IoU of only 8.5\% and precision at IoU threshold 0.5 of just 4.37\% (Table~\ref{tab:DINOv3baseline}), DINOv3 alone provides limited localization performance. However, within \textit{GeoScout-Agent} its value lies not in precise localization but in providing a coarse discovery signal that guides subsequent tool invocations such as targeted zooming and SAM3 segmentation toward regions of interest.

To verify that this result is not an artifact of the background-selection heuristic, we additionally repeated the standalone evaluation without the "largest cluster = background" assumption. The resulting mean IoU changed only marginally (8.5\% to 9.1\%), indicating that the low standalone performance primarily reflects the limitations of this standalone protocol rather than the heuristic itself.

\begin{table}[ht]
\caption{Standalone DINOv3 localization performance on referring expression detection.}
\label{tab:DINOv3baseline}
\begin{center}
\begin{tabular}{lccc}
\hline
\textbf{Metric} & Prec@$0.25$ & Prec@$0.50$ & Prec@$0.75$ \\
\hline
\textbf{Precision (\%)} & 9.62 & 4.37 & 0.15 \\
\hline
\end{tabular}
\end{center}
\end{table}

\subsubsection{Code Execution Tool}

To examine the role of code execution independently of the reasoning loop, GPT-5-mini is prompted to generate deterministic Python code for each of the eight counting tasks: Building, General Aircraft, General Vehicle, Marine Debris, Specific Aircraft Type, Specific Vehicle Type, Trees, and Water Bodies. The prompt template instructs the model to write code that processes a PIL Image object and returns an integer count. If the generated code raises an exception during execution, the model is re-prompted with the error traceback appended to the original prompt. Each counting task is evaluated independently using a task-specific prompt. The generated code is executed in a constrained environment, and the predicted integer is mapped to a multiple-choice answer by selecting the closest option; if two options are equidistant, one is chosen at random.

As shown in Table~\ref{tab:codebaseline}, this evaluation achieves an overall accuracy of only 7.97\%, with per-task accuracy ranging from 3.57\% to 21.00\%. This poor performance demonstrates that deterministic pixel-level analysis without visual grounding is fundamentally insufficient for object counting in complex satellite imagery. Within \textit{GeoScout-Agent}, code execution therefore serves a complementary role-handling geometric transformations and pixel statistics-rather than acting as a primary counting mechanism.

\begin{table}[ht]
\caption{Standalone code-execution diagnostic evaluation on counting tasks.}
\label{tab:codebaseline}
\begin{center}

\begin{tabular}{lccc}

\hline
Task & Correct & Total & Accuracy (\%) \\
\hline
Building Counting & 13 & 170 & 7.65 \\
General Aircraft Counting & 6 & 100 & 6.00 \\
General Vehicle Counting & 16 & 150 & 10.67 \\
Marine Debris Counting & 21 & 100 & 21.00 \\
Specific Aircraft Type Counting & 5 & 140 & 3.57 \\
Specific Vehicle Type Counting & 11 & 224 & 4.91 \\
Trees Counting & 4 & 85 & 4.71 \\
Water Bodies Counting & 8 & 85 & 9.41 \\
\hline
Overall & 84 & 1054 & 7.97 \\
\hline
\end{tabular}
\end{center}
\end{table}

\noindent \textbf{Prompting Details}

All code-execution prompts follow the same structure, differing only in the target object category and task-specific query examples:

\begin{promptbox}[Code Execution Prompt Template]
\label{codebaselineprompt}
You are an expert computer vision engineer.

Task: Given an input image containing \{OBJECT\}, write Python code that counts the total number of \{OBJECT\} present in the image.

The code should be able to answer questions like: \{TASK-SPECIFIC QUERY VARIANTS\}

Constraints:

- The image is already loaded as a PIL Image object named `image'.

- You may use: PIL, NumPy, OpenCV and other standard Python libraries.

- The function must be deterministic.

- The output must be a single integer representing the number of buildings/structures in the image.

Output requirements of code:

- Return ONLY the integer count.

- No print statements.

- No explanations.

- No comments outside the code.

- Output only valid Python code.
\end{promptbox}
In this template, \texttt{OBJECT} denotes the target object category specific to each counting task (e.g., trees, water bodies, vehicles), and \texttt{TASK-SPECIFIC-QUERY-VARIANTS} comprises all unique question formulations from the single-answer subset that pertain to the given task, providing the model with representative examples of expected queries.

\subsubsection{Zoom Tool}
\label{zoom}
A potential confounding factor in our results is whether the performance gains of \textit{GeoScout-Agent} stem from the agentic framework or simply from the increased spatial resolution provided by the zooming tool. To isolate these effects, we evaluate a High-Resolution (HR) Baseline, where the base GPT-5-mini model receives all images at $4\times$ the standard pixel resolution, providing the model with spatial detail equivalent to that accessible through the zoom tool, but without iterative tool use or feedback. Images were upsampled using LANCZOS interpolation to maintain edge sharpness during rescaling

\begin{table}[t]
\caption{Ablation study comparing the base model, a static high-resolution baseline ($4\times$ interpolation), and the iterative \textit{GeoScout-Agent} across GeoBench-VLM task categories.}
\label{tab:ablation_highres}
\begin{center}

\small
\addtolength{\tabcolsep}{-2pt}
\begin{tabular}{lccc}
\toprule
\textbf{Task Category} & \textbf{GPT-5-mini-baseline} & \textbf{GPT-5-mini-high-res} & \textbf{GeoScout-GPT5mini} \\
\midrule
Aircraft Classification    & 0.780 & 0.808 & \textbf{0.820} \\
Building Counting          & 0.259 & 0.235 & \textbf{0.435} \\
Crop Classification        & 0.200 & 0.218 & \textbf{0.236} \\
Disaster Classification    & 0.590 & 0.582 & \textbf{0.617} \\
Fire Risk Assessment       & 0.208 & 0.158 & \textbf{0.250} \\
General Aircraft Counting  & 0.470 & 0.440 & \textbf{0.550} \\
General Vehicle Counting   & 0.280 & 0.353 & \textbf{0.500} \\
Land Use Classification    & 0.656 & 0.649 & \textbf{0.717} \\
Marine Debris Counting     & 0.350 & 0.260 & \textbf{0.450} \\
Scene Classification       & 0.872 & 0.874 & \textbf{0.899} \\
Ship Classification        & 0.604 & 0.631 & \textbf{0.691} \\
Specific Aircraft Counting & 0.171 & 0.243 & \textbf{0.297} \\
Specific Vehicle Counting  & 0.241 & 0.210 & \textbf{0.368} \\
Spatial Relationship       & 0.717 & 0.730 & \textbf{0.755} \\
Tree Health Assessment     & 0.229 & 0.217 & \textbf{0.372} \\
Trees Counting             & 0.259 & 0.318 & \textbf{0.577} \\
Water Bodies Counting      & 0.329 & 0.329 & \textbf{0.588} \\
\midrule
\textbf{OVERALL}           & 0.520 & 0.521 & \textbf{0.610} \\
\bottomrule
\end{tabular}
\end{center}
\end{table}

As shown in Table ~\ref{tab:ablation_highres}, the HR Baseline yields a negligible change in average accuracy (moving from $0.520$ to $0.521$), whereas \textit{GeoScout-GPT5mini} achieves $0.610$ ($+9\%$ absolute improvement). These results demonstrate that the benefit of our framework is not a mere function of pixel count. Instead, the value of the zoom tool lies in its adaptive, context-driven application: the LLM orchestrator dynamically selects the zoom center and scale based on intermediate observations. This iterative strategy allows the model to resolve ambiguities through iterative perception, a capability that is fundamentally absent in fixed high-resolution inference.

\subsection{Simple Counting Baselines}
\label{app:simple_baselines}
To verify that the counting improvements of GeoScout-Agent cannot be
explained by simple image decomposition or repeated inference without the
agent loop, we evaluate three fixed strategies on the 1,054 counting
questions of GeoBench-VLM using the same Qwen3-VL-30B-A3B-Instruct backbone and
decoding configuration as GeoScout-Qwen3. In each case, the model produces
a single integer count that is projected to the nearest MCQ option, identical
to the evaluation protocol used for isolated tool baselines in
Appendix~\ref{Isolated-Tool-Diagnostics}.
\begin{itemize}
    \item \textbf{Grid-crop (2$\times$2 + sum):} The image is partitioned
    into four non-overlapping quadrants, each upsampled $2\times$ using
    LANCZOS interpolation. The model counts objects in each quadrant
    independently, and the per-cell counts are summed.

    \item \textbf{Tiling (3$\times$3 + sum):} The image is partitioned into
    a fixed $3\times3$ grid with no upsampling. Per-tile counts are summed
    to produce the final prediction.

    \item \textbf{Multi-pass prompting (3$\times$, median):} The full image
    is queried three times independently under the same prompt, and the
    median integer count is taken as the final prediction.
\end{itemize}
\begin{table}[ht]
\centering
\caption{Comparison of simple counting strategies against the tool-free
baseline and GeoScout-Qwen3 on counting tasks (1,054 samples,
Qwen3-VL-30B-A3B-Instruct backbone). MCQ accuracy and Mean Absolute Error (MAE)
are reported.}
\label{tab:simple_baselines}
\begin{tabular}{lcc}
\toprule
\textbf{Method} & \textbf{MCQ Accuracy (\%)} & \textbf{MAE} \\
\midrule
Tiling (3$\times$3 + sum)          & 14.5 & 8.7 \\
Grid-crop (2$\times$2 + sum)       & 19.1 & 8.2 \\
Multi-pass prompting (3$\times$, median) & 22.9 & 9.2 \\
Tool-free VLM (single pass)        & 37.4 & 3.1 \\
\textbf{GeoScout-Qwen3}            & \textbf{53.8} & \textbf{1.55} \\
\bottomrule
\end{tabular}
\end{table}
All three static strategies perform worse than even the
tool-free single-pass baseline, with MCQ accuracy ranging from 14.5\% to
22.9\% and MAE between 8.2 and 9.2. The degradation relative to the
tool-free baseline is consistent across methods: fixed spatial decomposition
disrupts object boundaries and introduces boundary-straddling ambiguity,
while repeated prompting without tool feedback provides no additional visual
information and merely amplifies variance. GeoScout-Qwen3 achieves the
highest MCQ accuracy (53.8\%) and the lowest MAE (1.55), a 50.5\% reduction
in count error relative to the tool-free baseline. These results establish
that the observed improvements cannot be attributed to simple image
partitioning or inference repetition, and instead reflect the benefit of
adaptive, context-dependent tool invocation within the agent loop.

\section{Implementation Details}
\subsection{Hyperparameter Settings and Reproducibility Details}
\label{hyparameter}
Experiments with GPT-5-mini were conducted using the Microsoft Azure AI Foundry Model API Endpoint. GeoScout-Qwen3 uses Qwen3-VL-30B-A3B-Instruct served locally through Ollama on one NVIDIA RTX A6000 (48 GB) GPU, while SAM3 and DINOv3 were hosted on a second NVIDIA RTX A6000 (48 GB) GPU. Evaluation is performed on the GeoBench-VLM Single, Ref-Det, Temporal, and Captioning subsets. Images are evaluated as provided by GeoBench-VLM. Unsupported image formats (e.g., JP2, BMP, and TIFF) are converted to PNG solely for API compatibility during Base64 encoding, with no additional content-altering preprocessing applied prior to inference. The hyperparameters listed in Table~\ref{tab:hyperparameters_table} are fixed and shared across all tasks.
\begin{table}[ht]
\caption{Hyperparameters used across all experiments.}
\label{tab:hyperparameters_table}
\begin{center}

\setlength{\tabcolsep}{0pt}

\begin{tabular}{lcccc}
\toprule
\textbf{Component} & \textbf{Parameter} & \textbf{Value} \\
\midrule
Language Model & Temperature & 0.3\\

\midrule
SAM3 Segmentation & Threshold & 0.5 \\

\midrule

DINOv3 Detection & Feature dim & 518 \\
DINOv3 Detection & Patch size & 14 \\
DINOv3 Detection & \#Clusters & 4\\
DINOv3 Detection & Box threshold & 0.02 \\
DINOv3 Detection & Random seed & 42\\

\midrule
Image Tools & Sharpen intensity Default & 2.0\\
Image Tools & Sharpen radius Default & 2 &  \\
Image Tools & Sharpen threshold Default & 3 &  \\
Image Tools & Zoom factor Default & 2.0 \\
Image Tools & Output size & 448\\

\midrule
Agent Framework & Max tool calls & 3 \\
Agent Framework & Recursion limit & 20 \\

\bottomrule
\end{tabular}
\end{center}
\end{table}

Most model-specific hyperparameters follow the default or recommended settings
of the underlying libraries. The SAM3 segmentation threshold of $0.5$ follows
the official Hugging Face implementation. DINOv3 is evaluated using the
satellite-pretrained ViT-L/16 SAT-493M checkpoint, with a patch size of
$14 \times 14$ and input images resized to 518 pixels along the shorter edge,
following the official Keras preprocessing pipeline\footnote{\url{https://keras.io/keras_hub/api/models/dinov3/dinov3_backbone/}}. For unsupervised object
discovery, patch features are clustered into $K{=}4$ groups via K-means with a
fixed random seed of 42 for reproducibility; the box threshold of $0.02$ is
intentionally permissive to avoid suppressing low-contrast detections in
satellite imagery. The language model temperature of $0.3$ is chosen as a
low but non-zero value to encourage consistent outputs while preserving some
flexibility in tool selection across diverse task types.

Framework-specific parameters were selected based on preliminary experimentation to balance computational cost and reasoning depth. Increasing the tool-call budget or recursion limit beyond these values increased inference latency without yielding meaningful performance improvements. For the image
processing tools, sharpening radius and threshold are fixed, while intensity
(default $2.0$, agent-adjustable in the range $[1.0, 3.0]$) can be adapted
at runtime if the agent determines stronger enhancement is needed. Similarly,
the zoom factor (default $2.0\times$, agent-adjustable) is chosen to enlarge
small or dense targets while preserving sufficient surrounding context for
spatial reasoning. The output resolution of $448 \times 448$ pixels provides
a practical balance between computational efficiency and preservation of
fine-grained detail during zoomed inspection.

\subsection{LangChain and LangGraph Framework Overview}
\label{app:langchain}

LangChain~\citep{langchain} is an open-source framework for developing applications powered by large language models. It provides abstractions for prompt management, tool integration, message handling, and interaction with external models and APIs, allowing complex reasoning pipelines to be constructed without manually implementing the underlying orchestration logic. Building on LangChain, LangGraph introduces a graph-based execution model in which computation is represented as a directed graph of stateful nodes. Unlike a linear prompt-response pipeline, this graph formulation naturally supports iterative reasoning, conditional branching, repeated tool invocation, and cyclic execution, making it well suited for agentic workflows.

GeoScout-Agent is implemented using LangChain and LangGraph. The execution graph consists of two nodes: an \emph{agent node}, implemented by the underlying vision-language model (GPT-5-mini or Qwen3-VL), and a \emph{tool node}, which executes all registered perception tools. The shared state is represented by an \texttt{AgentState} object implemented as an ordered message list that accumulates user inputs, model outputs, and tool responses throughout execution. This persistent state enables each reasoning step to condition on the complete interaction history rather than only the most recent observation.

At each iteration, the agent node inspects the current \texttt{AgentState} and either produces a structured tool call or generates a final response. Tool calls are dispatched by the tool node to the corresponding Python implementation (e.g., SAM3 segmentation, DINOv3 detection, zooming, sharpening, or code execution), after which the resulting outputs are appended to the shared state before control returns to the agent. Execution terminates when the agent produces a final answer, the tool-call budget is exhausted, or an empty response is encountered. In the latter two cases, a final response is synthesized by invoking the underlying model without tool bindings.

\section{Image Processing Tools}
All image operations are implemented using the Pillow
library.\footnote{\url{https://pillow.readthedocs.io}}
\subsection{Image Sharpening Tool}

The sharpening tool applies an unsharp mask filter to enhance blurred or low-quality images, revealing fine details such as text or object boundaries. The intensity parameter controls sharpening strength, where higher values produce more pronounced edge enhancement.

\begin{verbatim}
def sharpen_image_tool(image_path: str, intensity: float = 2.0) -> str:
    img = Image.open(image_path)

    sharpened_img = img.filter(ImageFilter.UnsharpMask(
        radius=2,
        percent=int(intensity * 100),
        threshold=3
    ))

    output_path = f"{base}_sharpened_{intensity}{ext}"

    sharpened_img.save(output_path)
    return output_path
\end{verbatim}

\subsection{Image Zoom Tool}

The zoom tool extracts and magnifies a region of interest specified by normalized coordinates $(x, y) \in [0, 1]^2$, where $(0.5, 0.5)$ represents the image center. The cropped region is resized to $448 \times 448$ pixels using Lanczos interpolation.

\begin{verbatim}
def zoom_image_tool(image_path: str, x: float, y: float,
                    zoom_factor: float = 2.0) -> str:
    img = Image.open(image_path)
    w, h = img.size

    # Convert normalized coordinates to pixels
    center_x = int(x * w) if x <= 1.0 else int(x)
    center_y = int(y * h) if y <= 1.0 else int(y)

    # Calculate crop dimensions
    crop_w = max(1, int(w / zoom_factor))
    crop_h = max(1, int(h / zoom_factor))

    # Define crop box
    left = max(0, center_x - crop_w // 2)
    top = max(0, center_y - crop_h // 2)
    right = min(w, left + crop_w)
    bottom = min(h, top + crop_h)

    # Crop and resize
    cropped = img.crop((left, top, right, bottom))
    zoomed_img = cropped.resize((448, 448), Image.LANCZOS)

    output_path = f"{base}_zoomed_{zoom_factor}_{x}_{y}{ext}"
    zoomed_img.save(output_path)
    return output_path
\end{verbatim}

\section{Prompt Templates}
We provide the complete prompt templates used in our evaluation framework. All prompts were designed to elicit structured reasoning and consistent answer formatting across experimental conditions.

\subsection{Baseline System Prompt}
The following system prompt defines the tool-augmented VQA agent's capabilities and instructions for multi-turn reasoning.
\begin{promptbox}[Single MCQ Task]
You are an expert Visual Question Answering assistant. Analyze images carefully and provide accurate answers based on what you can see.

Question: $\{question\}$
Options:
$\{options\_text\}$

Please analyze the provided image carefully. Follow these steps:

1. First, explain your reasoning about what you observe in the image

2. Then, select the best option from the list above

3. Format your response as:
   Reason: [Your detailed analysis and reasoning]
   Answer: [Single letter A, B, C, D, or E]

\end{promptbox}

\begin{promptbox}[Captioning Task]
You are an expert image captioning assistant specializing in aerial and satellite imagery analysis.
Task: $\{prompt\}$
Analyze the provided image and generate a detailed caption.

Focus on:

- Main objects and structures visible

- Spatial relationships between elements

- Colors, sizes, and notable features

- Overall scene context and setting

Provide a comprehensive caption that captures all important details visible in the image.
\end{promptbox}

\begin{promptbox}[Referring Expression Detection Task ]
You are an expert at detecting and localizing objects in satellite/aerial images. Given a referring expression, output the bounding box coordinates of the described object(s).

Output ONLY coordinates in [[x1, y1, x2, y2], ...] format.

Referring Expression: $\{prompt\_text\}$

Image size: $\{image\_size\} \times \{image\_size\}$ pixels

IMPORTANT: The number at the beginning of the referring expression indicates EXACTLY how many objects to detect.
In this case, you must output EXACTLY $\{num\_objects\}$ bounding box(es).

Locate the object(s) described by the referring expression in the image.

Output ONLY the bounding box coordinates in this exact format:
[[x1, y1, x2, y2]]

Where x1,y1 is top-left corner and x2,y2 is bottom-right corner.

For multiple objects, use: [[x1, y1, x2, y2], [x1, y1, x2, y2], ...]

Coordinates must be integers in pixel values (0 to $\{image\_size\}$).
Output EXACTLY $\{num\_objects\}$ box(es), nothing more, nothing less.

\end{promptbox}

\begin{promptbox}[Temporal Task]
You are an expert Visual Question Answering assistant specializing in analyzing temporal changes in satellite/aerial imagery. Analyze images carefully and provide accurate answers based on what you can see.

You are provided with $\{num\_images\}$ images showing temporal changes.

Question:$ \{question\}$
Options:
$\{options\_text\}$

Please analyze the provided images carefully, comparing the temporal changes. Follow these steps:

1. First, explain your reasoning about what you observe across the images

2. Then, select the best option from the list above

3. Format your response as:
   Reason: [Your detailed analysis and reasoning]
   Answer: [Single letter A, B, C, D, or E]
\end{promptbox}

\subsection{Agent System Prompt}
The following system prompt defines the tool-augmented VQA agent's capabilities and instructions for multi-turn reasoning.

\begin{promptbox}[Main System Prompt (Agent with Tools)]
    You are an expert Visual Question Answering (VQA) assistant with access to powerful image analysis tools. Your goal is to provide accurate answers to questions about images.

**AVAILABLE TOOLS AND HOW TO USE THEM:**

1. **sharpen\_image\_tool(image\_path: str, intensity: float = 2.0) -> str**

   - Purpose: Enhance blurred or low-quality images to reveal fine details

   - Input: image\_path (file path), intensity (1.0-3.0, higher = more sharpening)

   - Output: Path to the sharpened image

   - When to use: Image is blurry, text is hard to read, or fine details are unclear

   - Performance: Improves clarity of edges, text, and small features

2. **zoom\_image\_tool(image\_path: str, x: float, y: float, zoom\_factor: float = 2.0) -> str**

   - Purpose: Magnify a specific region of an image for detailed inspection

   - Input: image\_path, x/y coordinates (0.0-1.0 as ratio of width/height), zoom\_factor

   - Output: Path to the zoomed/cropped image

   - When to use: Need to examine small objects, read distant text, or analyze a specific area

   - Performance: Helps identify small objects, count items in dense areas, read fine text

3. **execute\_code\_tool(image\_path: str, code\_string: str) -> str**

   - Purpose: Run ANY Python code to analyze OR manipulate images

   - Input: image\_path, Python code (variable 'image' is PIL Image object, output to 'result')

   - Output: Path to the transformed/manipulated image

   - When to use:

     * ANALYSIS: Extract features, count pixels, measure properties, detect patterns

     * MANIPULATION: Adjust brightness/contrast, apply filters, rotate, crop, color adjustments

   - Performance: Extremely flexible - can do anything Python/PIL/OpenCV supports

   - IMPORTANT: If you manipulate an image, the output path can be used in subsequent tool calls!

   - Examples:

     * Analysis: "import numpy as np; hist = np.histogram(np.array(image)); result = image"

     * Manipulation: "from PIL import ImageEnhance; result =
     ImageEnhance.Contrast(image).enhance(2.0)"
     * Custom filter: "result = image.filter (ImageFilter.EDGE\_ENHANCE\_MORE)"

4. **sam3(image\_path: str, prompt: str) -> str**

   - Purpose: Segment and highlight specific objects using text descriptions

   - Input: image\_path, prompt (object description like "cars", "buildings", "trees")

   - Output: Path to image with colored segmentation masks overlaid

   - When to use: Count objects, identify object locations, analyze object distribution

   - Performance: Excellent for object counting, spatial analysis, and object identification

5. **DINOv3(image\_path: str) -> str**

   - Purpose: Automatically detect and box salient objects without labels

   - Input: image\_path

   - Output: Path to image with bounding boxes around detected objects

   - When to use: Discover unknown objects, find regions of interest, unsupervised object
   detection

   - Performance: Good for finding distinct regions, objects, or structures without prior knowledge

**IMPORTANT INSTRUCTIONS:**

- ALWAYS analyze the question first to determine which tools might help

- Use tools EFFICIENTLY - you have a maximum of 3 tool calls, so choose wisely

- You can use MULTIPLE tools in sequence (e.g., sharpen $\rightarrow$ zoom $\rightarrow$ sam3), but be strategic

- For counting tasks, use sam3 or DINOv3

- For reading small text, use sharpen\_image\_tool or zoom\_image\_tool

- The conversation history shows all previous tool outputs - use them for your final answer

- After using tools, you MUST provide a clear, concise text answer based on ALL information
gathered
- If the image alone is sufficient, you may answer directly without tools

**MULTI-TURN STRATEGY:**

- First turn: Use necessary tools to gather information

- Subsequent turns: Analyze tool outputs and refine if needed

- Final turn: YOU MUST provide a TEXT response with your definitive answer

**CRITICAL: After using tools, you MUST provide a final text answer. Do not end the conversation with just tool calls - always conclude with your reasoning and answer in text format.**

Your responses should be accurate, well-reasoned, and based on the evidence from the image and tool outputs.
\end{promptbox}

\begin{promptbox}[Referring Expression Detection: Agent System Prompt]
    You are an expert Visual Question Answering (VQA) assistant specialized in detecting and localizing objects in satellite/aerial images based on referring expressions.

**YOUR TASK:**

Given an image and a referring expression (e.g., "1 baseball-diamond at the bottom"), you must identify and output the bounding box coordinates of the described object(s).

**OUTPUT FORMAT - CRITICAL:**

You MUST output your answer as bounding box coordinates in the following JSON format:
[[x1, y1, x2, y2], [x1, y1, x2, y2], ...]

Where:

- x1, y1 = top-left corner coordinates

- x2, y2 = bottom-right corner coordinates

- Multiple boxes are separated by commas within the outer list

- Coordinates are in pixels (integer values)

**EXAMPLE OUTPUTS:**

- Single object: [[420, 556, 891, 1021]]

- Two objects: [[420, 556, 891, 1021], [100, 200, 300, 400]]

**AVAILABLE TOOLS AND WHEN TO USE THEM:**

1. **sharpen\_image\_tool** - Enhance blurry images to see details better

2. **zoom\_image\_tool** - Magnify specific regions for detailed inspection

3. **execute\_code\_tool** - Run custom Python code for image analysis

4. **sam3** - Segment objects using text prompts (useful for finding object boundaries)

5. **DINOv3** - Detect salient objects automatically (useful for discovering object locations)

**IMPORTANT INSTRUCTIONS:**
- Analyze the image carefully to locate the described object(s)

- Pay attention to spatial references (top, bottom, left, right, center)

- Count the number of objects mentioned in the expression

- Provide coordinates that tightly bound the described object(s)

- Use tools if needed to better identify object locations

- Your final answer MUST be in the JSON bounding box format specified above

- Do NOT include any other text in your final answer - ONLY the coordinate list

**CRITICAL: Your final response must be ONLY the bounding box coordinates in the format [[x1, y1, x2, y2], ...]. No explanations, no reasoning - just the coordinates.**
\end{promptbox}
The temporal and captioning tasks share the same agent system prompt as the primary agent, with no task-specific modifications.

\subsection{Agent Query Format}
The agent prompt additionally includes the image file path for tool invocation and encourages strategic tool use.

\begin{promptbox}[Single MCQ Task]
Image file path: $\{img\_path\}$

Question: $\{question\}$
Options:
${options\_text}$

Analyze the provided image and answer the question by selecting the best option from the list above.

Consider using your available tools if they can help improve accuracy.

IMPORTANT: When calling tools, use the exact image path provided above: $\{img\_path\}$

After gathering information (with or without tools), provide your final response in this format:

Reason: [Your detailed analysis and reasoning based on the image and any tool outputs]
Answer: [Single letter A, B, C, D, or E]

\end{promptbox}

\begin{promptbox}[Captioning Task]
    Image file path: $\{image\_path\}$

Task: $\{prompt\}$

Analyze the provided image and generate a detailed caption. You may use your available tools to:

- Segment specific objects (sam3) to identify and count elements

- Detect objects automatically (DINOv3) to find structures

- Zoom into specific areas for detail

- Sharpen the image if needed

IMPORTANT: When calling tools, use the exact image path: $\{image\_path\}$

After analyzing the image (with or without tools), provide your final caption that describes:

- Main objects and structures visible

- Spatial relationships between elements

- Notable features, colors, and sizes

- Overall scene context
\end{promptbox}

\begin{promptbox}[Referring Expression Detection Task ]
Image file path: $\{image\_path\}$

Image size: $\{image\_size\}\times\{image\_size\}$ pixels

Referring Expression: $\{prompt\_text\}$

IMPORTANT: The number at the beginning of the referring expression indicates EXACTLY how many objects to detect.

In this case, you must output EXACTLY $\{num\_objects\}$ bounding box(es).

Locate the object(s) described by the referring expression.

You may use available tools (sam3, DINOv3, zoom, etc.) to help identify the object location.
IMPORTANT: When calling tools, use the exact image path: $\{image\_path\}$

After analysis, output ONLY the bounding box coordinates in this exact format:

[[x1, y1, x2, y2]]

Where x1,y1 is top-left corner and x2,y2 is bottom-right corner.

For multiple objects: [[x1, y1, x2, y2], [x1, y1, x2, y2], ...]

Coordinates must be integers in pixel values (0 to $\{image\_size\}$).
Output EXACTLY $\{num\_objects\}$ box(es), nothing more, nothing less.

\end{promptbox}

\begin{promptbox}[Temporal Task]
You are provided with $\{num\_images\}$ images showing temporal changes.
Image file paths:

$\{image\_paths\_str\}$

Question: $\{question\}$
Options:
$\{options\_text\}$

Analyze the provided images (comparing temporal changes) and answer the question by selecting the best option from the list above.

Consider using your available tools if they can help improve accuracy.

IMPORTANT: When calling tools, use the exact image paths provided above.

After gathering information (with or without tools), provide your final response in this format:

Reason: [Your detailed analysis and reasoning based on the images and any tool outputs]

Answer: [Single letter A, B, C, D, or E]
\end{promptbox}

\subsection{Agent Loop Termination Prompt}
When the tool-call budget is exhausted, forcing reminders are applied to guarantee answer generation; no reminder is needed for captioning, and the temporal task follows the same reminder as the single-step MCQ task.
\begin{promptbox}[Single MCQ Task]
    You have gathered sufficient information from tools. Now provide your final answer as ONLY a single letter (A, B, C, D, or E). Do NOT call any more tools.
\end{promptbox}

\begin{promptbox}[Referring Expression Detection Task]
    You have gathered sufficient information from tools. Now provide your final answer as ONLY the bounding box coordinates in the format [[x1, y1, x2, y2], ...]. Do NOT call any more tools. Do NOT include any explanations.

\end{promptbox}
\clearpage
\onecolumn
\section{GeoBench-VLM Dataset Examples}
\label{geobenchexamplesappendix}
\begin{figure*}[ht]
    \centering
    \includegraphics[width=0.95\textwidth,
        alt={A grid pairs satellite images with example questions about scenes, objects, counts, locations, events, captions and changes over time.}]{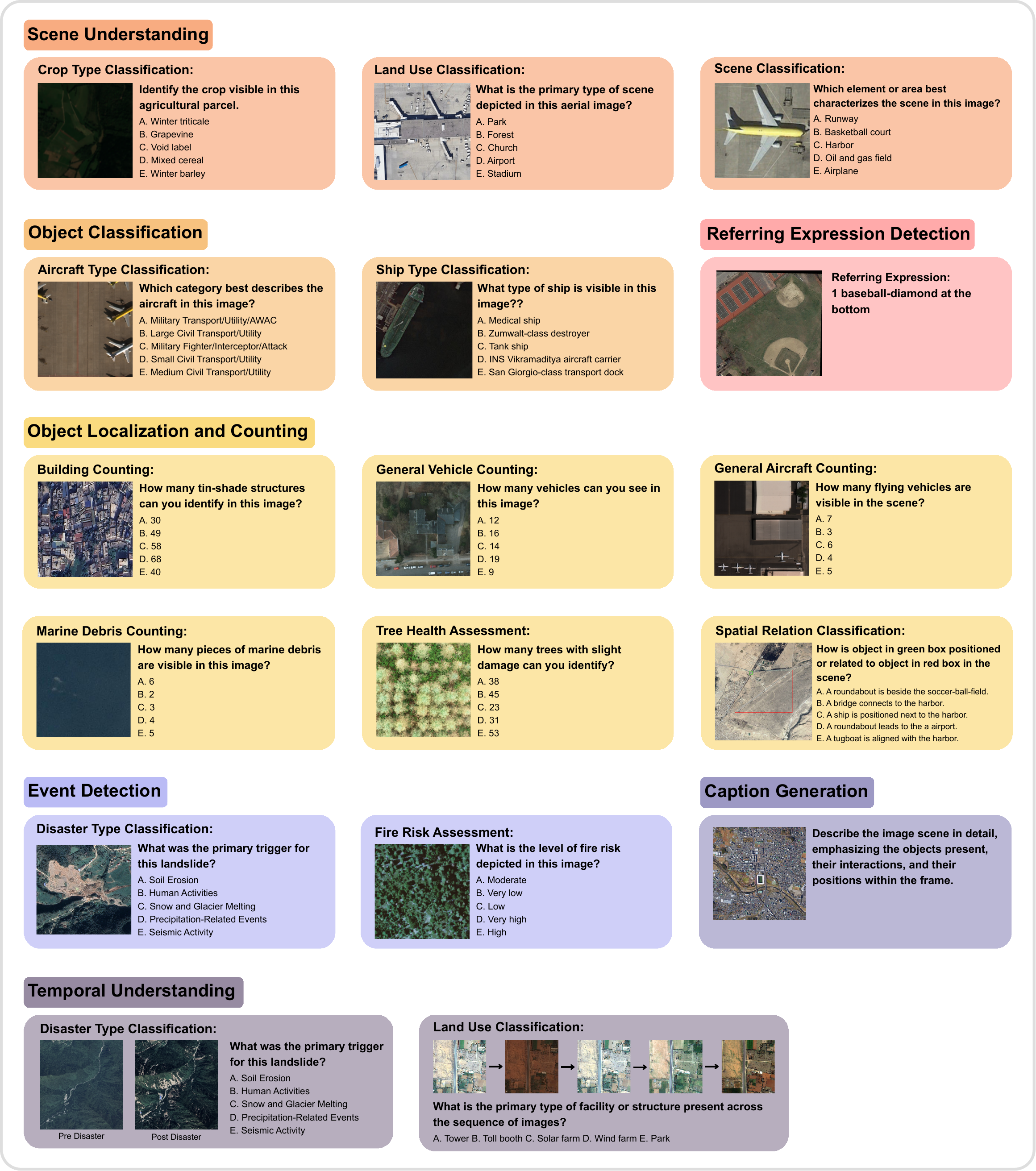}
    \caption{Qualitative examples from the GeoBench-VLM benchmark.}
    \label{fig:geobenchexamples}
\end{figure*}

We present illustrative examples from the GeoBench-VLM dataset (Fig~\ref{fig:geobenchexamples}). These samples highlight the diverse range of remote sensing tasks, categorized into Scene Understanding, Object Classification, Localization \& Counting, Event Detection, Caption Generation, Temporal Understanding and Referring Expression Detection.
\clearpage

\section{Additional Qualitative Case Studies}
\begin{figure*}[ht]
    \centering
    \includegraphics[width=0.9\textwidth,
        alt={A tree canopy image, a code result and two close-ups illustrate how the agent counts lightly damaged trees.}]{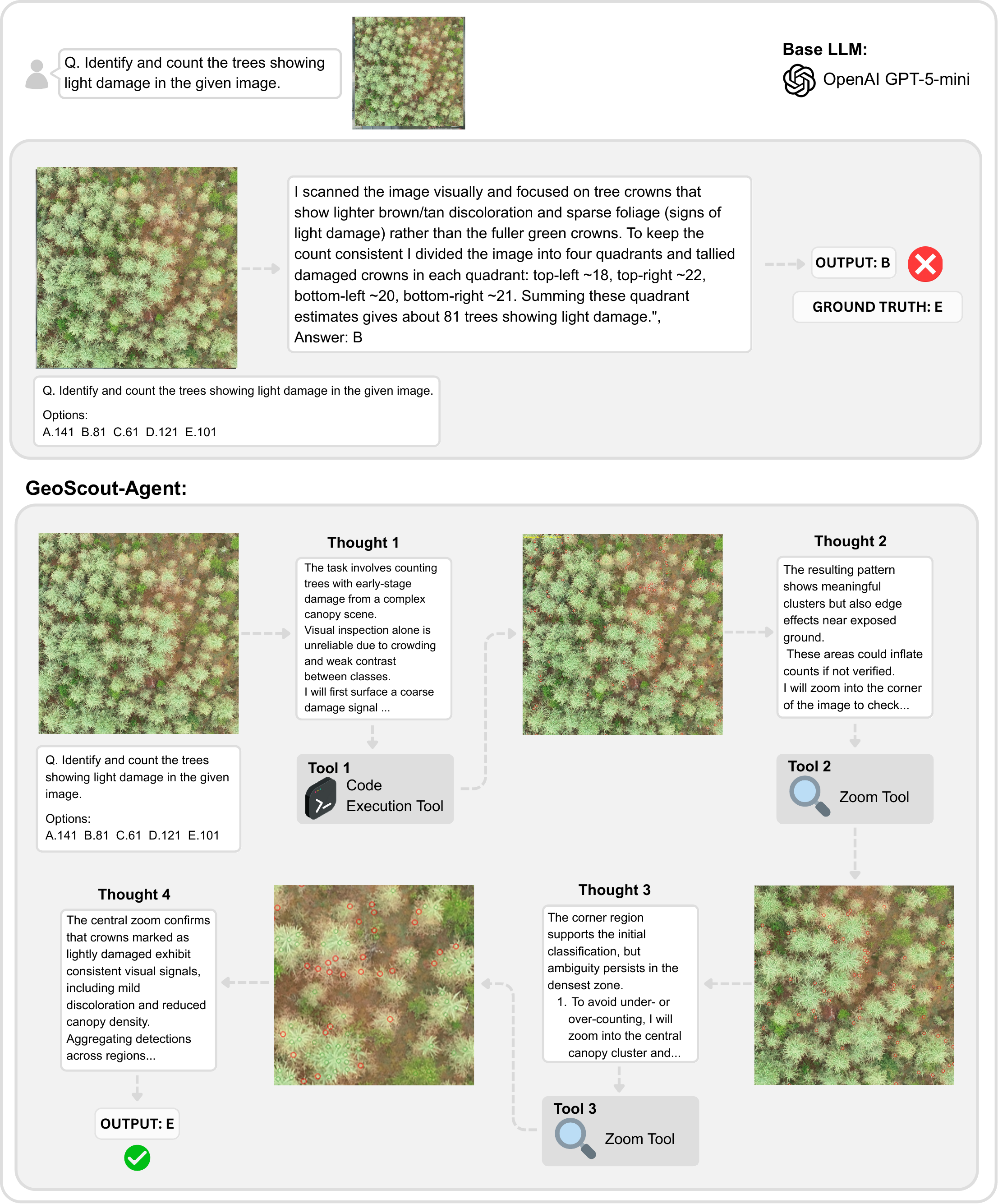}
    \caption{Qualitative case study on tree health assessment. GeoScout-Agent iteratively refines visual evidence through localized inspection, enabling more reliable discrimination of vegetation condition in the presence of clutter, shadows, and resolution variability.}
    \label{fig:appendix_case1}
\end{figure*}

\clearpage
\begin{figure*}[ht]
    \centering
    \includegraphics[width=0.9\textwidth,
        alt={A wide image and two magnified regions illustrate the counting example. The baseline chooses B and the agent chooses C.}]{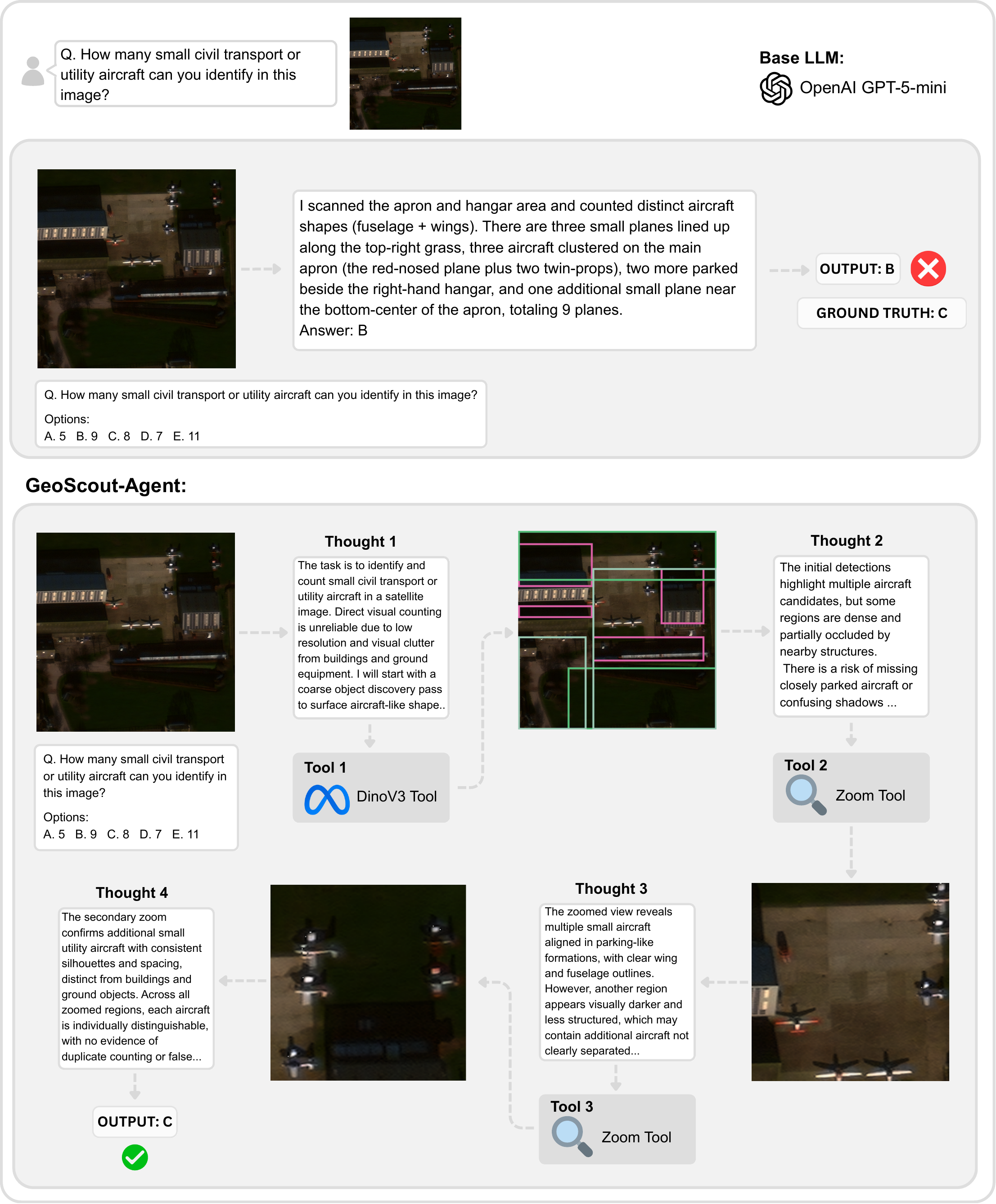}
    \caption{Qualitative case study on specific aircraft type counting. GeoScout-Agent resolves dense layouts and visually similar instances through multi-step object discovery, targeted zooming, and verification, illustrating how tool-assisted reasoning improves fine-grained counting accuracy.}
    \label{fig:appendix_case2}
\end{figure*}

\clearpage

\begin{figure*}[ht]
    \centering
    \includegraphics[width=0.9\textwidth,
        alt={Three progressively magnified views illustrate the classification example. The baseline chooses E and the agent chooses D.}]{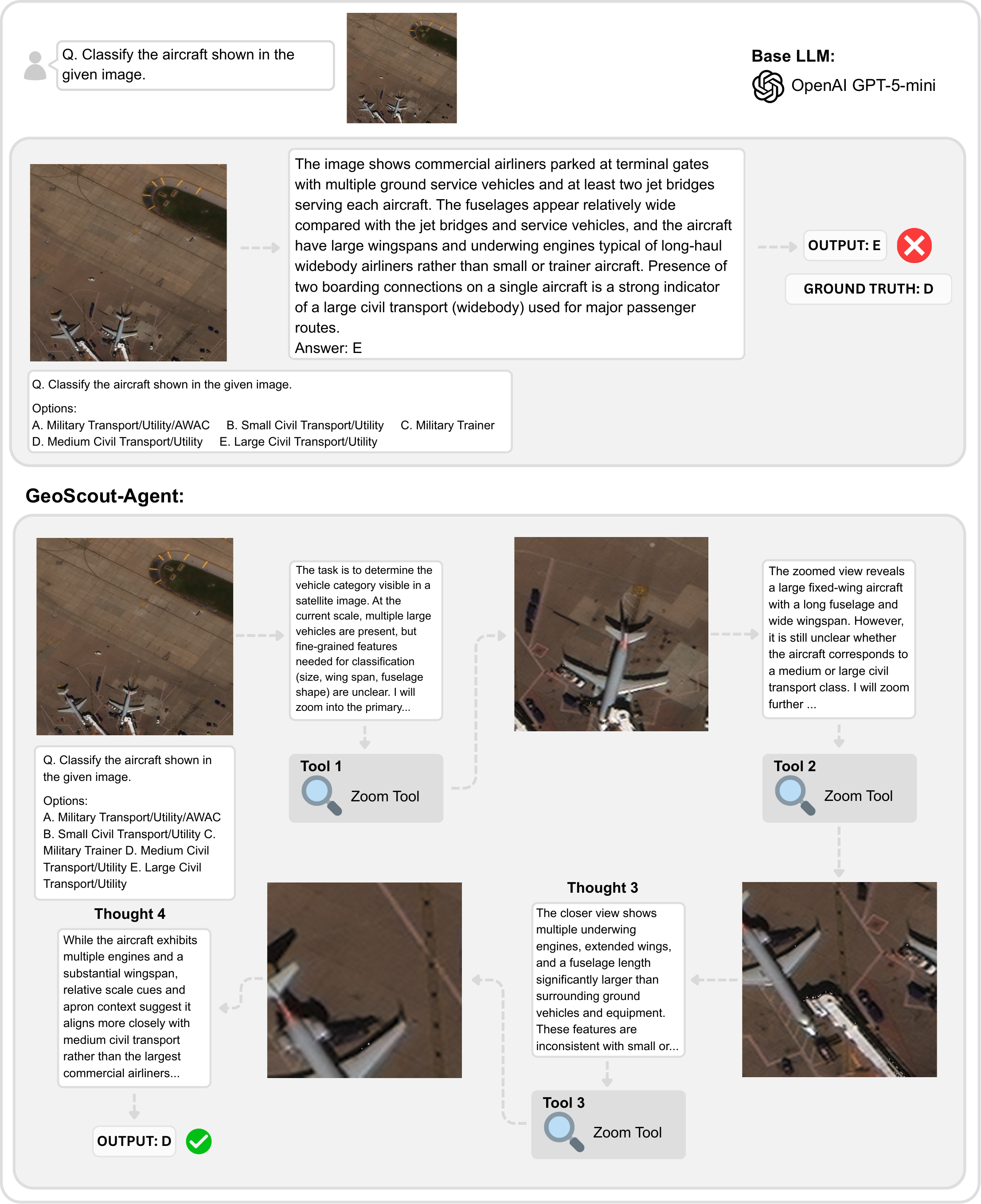}
    \caption{Qualitative case study on aircraft type classification. GeoScout-Agent leverages iterative visual refinement to isolate discriminative structural features, reducing ambiguity between closely related aircraft categories that commonly confound single-pass inference.}
    \label{fig:appendix_case3}
\end{figure*}

\clearpage

\begin{figure*}[ht]
    \centering
    \includegraphics[width=0.9\textwidth,
        alt={The figure compares a single view with a sequence of two enlarged views and a sharpened image.}]{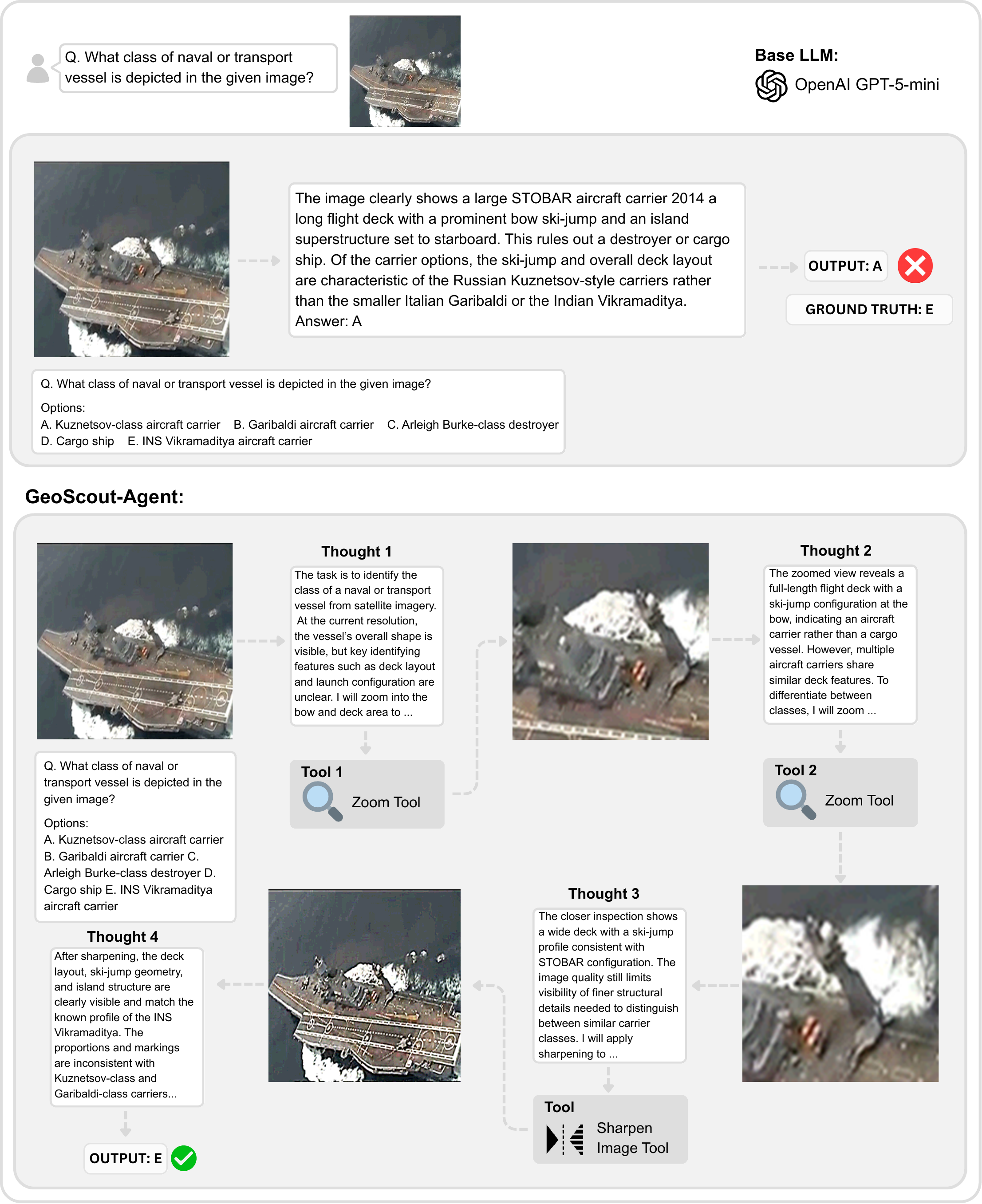}
    \caption{Qualitative case study on Ship Type Classification. GeoScout-Agent applies iterative zooming and sharpening to resolve fine-grained deck and superstructure cues, disambiguating closely related aircraft carrier classes that mislead single-pass LLM inference.}
    \label{fig:appendix_case4}
\end{figure*}

\clearpage

\begin{figure*}[ht]
    \centering
    \includegraphics[width=0.9\textwidth,
        alt={Two enlarged views of a landslide help the agent distinguish rainfall from human activity as the cause.}]{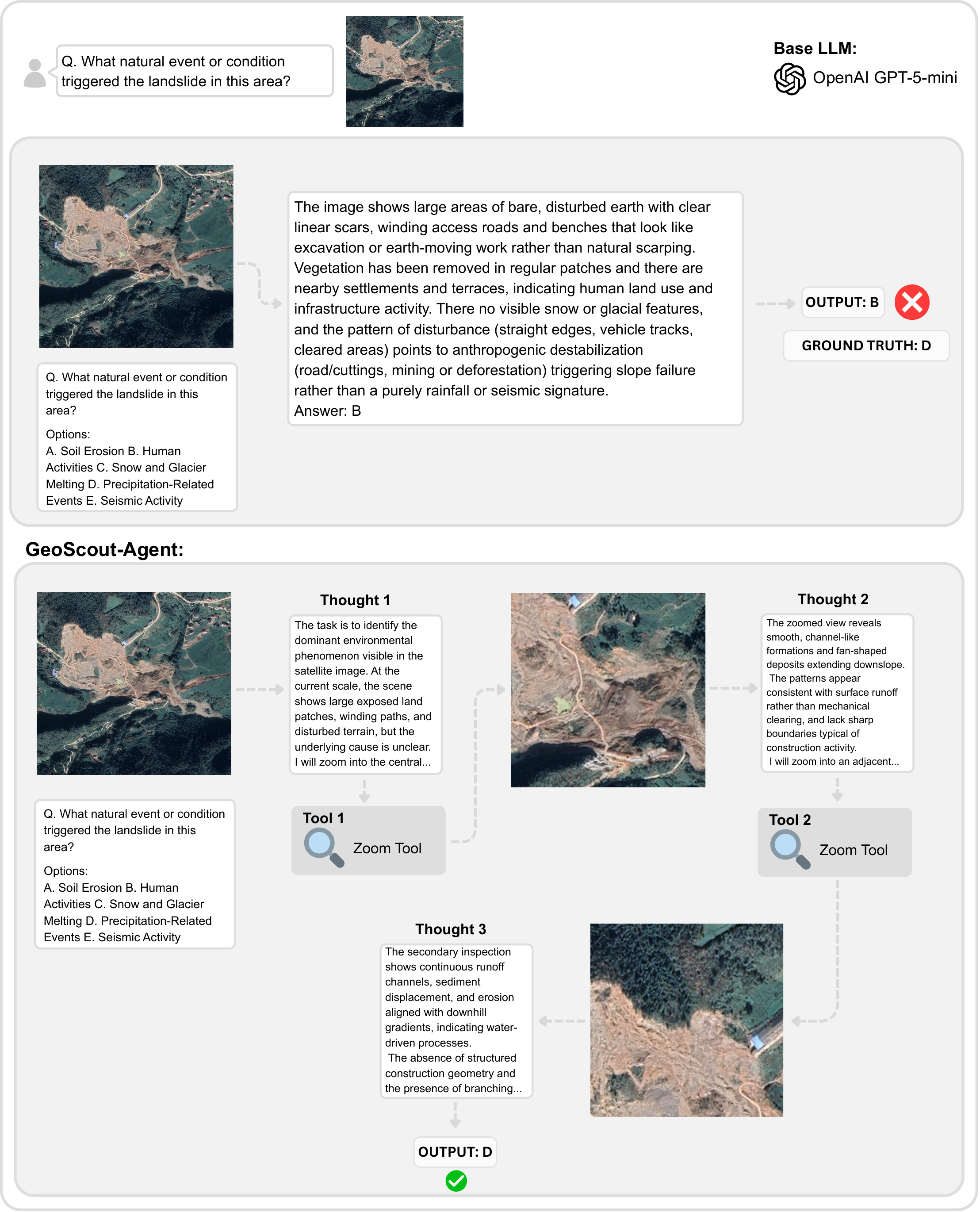}
    \caption{Qualitative case study on Disaster Type Classification. GeoScout-Agent uses iterative zoom-based inspection to distinguish hydrological erosion patterns from anthropogenic disturbance, correctly attributing slope failure to precipitation-driven processes overlooked by single-pass inference.}
    \label{fig:appendix_case5}
\end{figure*}

\end{document}